\documentclass{article}
\usepackage[T1]{fontenc}
\usepackage{microtype}
\usepackage{graphicx}
\usepackage{subcaption}
\usepackage{booktabs}
\usepackage{hyperref}

\PassOptionsToPackage{table}{xcolor}
\usepackage[preprint]{icml2027}
\makeatletter\renewcommand{\Notice@String}{\textit{Preprint. December 2026.}}\makeatother
\usepackage{amsmath,amssymb,mathtools}
\usepackage{amsthm}
\usepackage[capitalize,noabbrev]{cleveref}
\theoremstyle{plain}\newtheorem{proposition}{Proposition}
\usepackage{multirow}
\usepackage{array}
\usepackage{longtable}
\graphicspath{{figs/}}
\newcommand{\rii}{\textsc{RII}}
\newcommand{\ci}[2]{{\scriptsize[$#1$,\,$#2$]}}

\icmltitlerunning{Retrieval-Induced Inhibition}

\definecolor{jade}{HTML}{0C7A5B}\definecolor{plum}{HTML}{93246F}\definecolor{jadebg}{HTML}{E8F5EF}\definecolor{ink2}{HTML}{574F5C}
\newcommand{\up}[1]{\textcolor{jade}{$\mathbf{#1}$}}
\newcommand{\down}[1]{\textcolor{plum}{$\mathbf{#1}$}}
\newcommand{\nsig}[1]{$#1$}

\newcommand{\grp}[1]{\textit{\textcolor{ink2}{#1}}}

\makeatletter\g@addto@macro\normalsize{\abovedisplayskip 4pt plus 1pt minus 2pt\belowdisplayskip\abovedisplayskip\abovedisplayshortskip 2pt plus 1pt\belowdisplayshortskip 3pt plus 1pt}\makeatother
\AtBeginDocument{\setlength{\parskip}{5.5pt plus 1.5pt minus .5pt}}
\newcommand{\phase}[1]{\textbf{\textcolor{jade}{#1}}}
\usepackage{placeins}\usepackage{multicol}\usepackage{wrapfig}\usepackage{tabularx}
\newcommand{\note}[1]{\hfill{\footnotesize\textcolor{ink2}{$\triangleright$ #1}}}
\newcommand{\teaserfigure}{%
\begin{center}
\includegraphics[width=\textwidth]{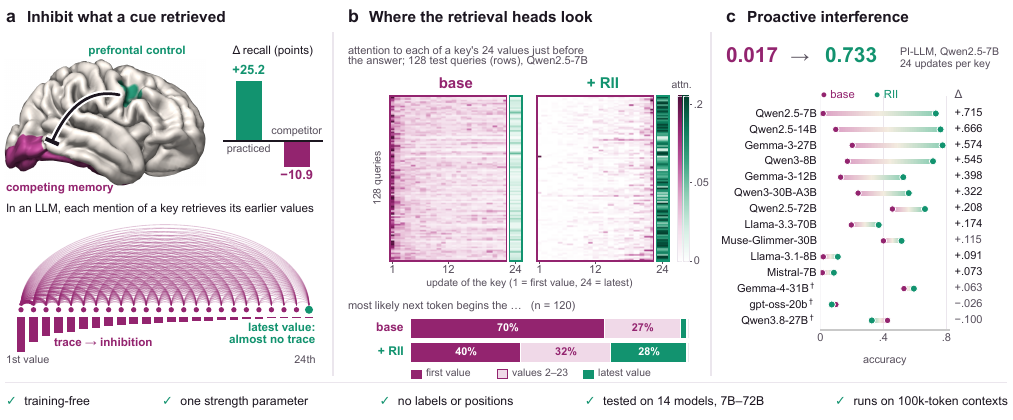}
\captionof{figure}{\textbf{Inhibiting what a cue retrieved reduces interference from outdated values, without training.}
``Base'' is the unmodified model. (a) Top: when people retrieve a memory, prefrontal control (green) suppresses the pattern of competing memories in visual cortex (purple;
locations from \citealp{wimber2015retrieval}). They later recall practiced items better, and competing items worse, than items of
unpracticed categories \citep{anderson1994remembering}. Bottom: the same principle in the language model Qwen2.5-7B. The text lists 24 values of a key, one after the other (dots); only the last is current. Arcs show how strongly each mention of the
key makes the model look back at earlier values. Bars show the \emph{trace}, the total of these looks for each value; \rii{} lowers later attention in proportion to it. Averages over 128 keys.
(b) Attention to each of the 24 values of a key just before the answer. Each row is one of 128 test queries. The base model looks at the
first value; with \rii{} it looks at the latest. Below: which value the most likely next token
begins, in a probe that asks for one key at a time (\cref{sec:mech}) ($n=120$, \cref{app:details}).
(c) Accuracy on PI-LLM, a test in which 46 keys are updated 24 times each and the model must report the latest value of every key, for fourteen models. $\Delta$ is the gain; grey values are not significant (\cref{tab:main}). $^\dagger$\rii{} is not recommended for this model, according to a check that is run before use (\cref{sec:mech}).}\label{fig:teaser}
\end{center}
}
\hypersetup{pdftitle={Remembering Can Cause Forgetting, and Should: Retrieval-Induced Inhibition Against Proactive Interference in LLMs},pdfauthor={Arya Fayyazi, Saeid Shokoufa, Seyedarmin Azizi, Erfan Baghaei Potraghloo, Mehdi Kamal, Massoud Pedram}}
\begin{document}
\twocolumn[
\icmltitle{Remembering Can Cause Forgetting, and Should:\\ Retrieval-Induced Inhibition Against Proactive Interference in LLMs}
\begin{icmlauthorlist}
\icmlauthor{Arya Fayyazi}{usc}
\icmlauthor{Saeid Shokoufa}{usc}
\icmlauthor{Seyedarmin Azizi}{usc}\linebreak
\icmlauthor{Erfan Baghaei Potraghloo}{usc}
\icmlauthor{Mehdi Kamal}{usc}
\icmlauthor{Massoud Pedram}{usc}
\end{icmlauthorlist}
\icmlaffiliation{usc}{University of Southern California, Los Angeles, CA, USA}
\icmlcorrespondingauthor{Arya Fayyazi}{afayyazi@usc.edu}
\icmlkeywords{proactive interference, attention, memory, retrieval-induced forgetting, training-free intervention, induction heads}
\vskip 0.1in
\teaserfigure
\vskip 0.02in
]
\printAffiliationsAndNotice{}

\begin{abstract}
When a fact changes within a text, a language model should give the latest value, but it often gives an old one.
The more often the fact has changed, the worse this \emph{proactive interference} becomes, and prompting barely helps. Human memory has a remedy:
retrieving one memory suppresses the competing memories that it brings up. We turn this principle into \emph{retrieval-induced inhibition}
(\rii{}), a change to the attention of a trained model that needs no further training and no labels. Some attention heads look back at what followed the current words when they last appeared.
While the model reads, \rii{} records what these heads look at, and then lowers later attention to it. When every key in a list is updated 24 times, accuracy rises from 0.017 to 0.733 for
Qwen2.5-7B and from 0.457 to 0.664 for Qwen2.5-72B. On questions about revised facts, \rii{} improves ten of fourteen models, by up to 0.48.
The gains extend to paraphrased updates and to benchmarks made by others, and exceed those of published training-free methods. The cost falls on
valid facts that resemble the changed ones. A check without labels warns of models in which \rii{} would also inhibit current values. Code: \url{https://github.com/AryaFayyazi/RII}.
\end{abstract}

\section{Introduction}
Large language models (LLMs) read long texts in which facts change: dialogues, the notes that an AI agent keeps, logs and documents. When a value is updated, the
model should answer with the latest one. Often it does not. \citet{wang2025unable} give models a long list of entries such as ``fruit: apple'', in which 46 keys (here ``fruit'') receive new values again and again in mixed order, and then ask for
each key's current value. Accuracy falls steadily toward zero as updates accumulate, and most errors are \emph{old} values of the same key. Telling the model
to forget, inserting a message that resets the task, and letting it reason step by step recover less than ten percentage points. The same failure appears across dozens of models
\citep{chattaraj2026remember, qiao2026diagnosing}.

Psychologists call this failure \emph{proactive interference}: old memories intrude when we try to recall new ones. Existing remedies
for language models either train an extra module that forgets \citep{xie2026learning} or must be told where in the text the old and new values are
\citep{guo2026context}. Natural text does not provide this.

Human memory offers a different remedy. A \emph{cue} is whatever brings a memory to mind, such as a name. When a cue retrieves one memory, competing memories that share the cue are suppressed
\citep{anderson1994remembering}. This is called \emph{retrieval-induced forgetting}, and it is visible in the activity of visual cortex \citep{wimber2015retrieval}. The same process supports
updating: new information about a cue brings back the old information, which can then be put aside \citep{wahlheim2013remembering}. Two
features matter. The trigger is \emph{retrieval}, not age. The target is \emph{what was retrieved}, not everything that is old.

Transformers, the networks behind today's language models, already contain the retrieval half of this process. Some of their attention heads, called \emph{induction heads} \citep{olsson2022context}, respond to repeated
text by looking at what followed it before. When a key reappears with a new value, these heads look back at the old values
(\cref{fig:teaser}a). Our method, \emph{retrieval-induced inhibition} (\rii{}), adds the missing half. It records what these heads retrieve while the model reads, and inhibits exactly that
content afterwards: the model attends to it less. \Cref{sec:background} introduces the terms we use, with an example, and \cref{app:terms} lists them.

\textbf{Contributions.} \emph{A mechanism.} \rii{} is a rule that changes attention. It needs neither training nor labels (examples with known answers), and one parameter sets its strength. Once a text has been processed, any number of questions about it can be answered.
We prove that, under a simple condition, the latest value of a key is never inhibited (\cref{sec:method}).

\emph{Large and broad gains.} \rii{} reduces interference in models with 7 to 72 billion parameters, on lists of updates, revised facts, paraphrased
updates and benchmarks made by others, and beats published methods that need no training (\cref{sec:results}).

\emph{An explanation.} The heads that retrieve stale values also help produce stale answers. This explains why some model
families gain less. In some newer models, \rii{} would also inhibit current values. A check that needs no labels finds these models before use (\cref{sec:mech}).

\section{Background and terms}\label{sec:background}
\textbf{The task.} A model reads a text, called the \emph{context}, and then answers a question about it. We study contexts in which facts change. Our running example is a text that says ``Alice works at Acme'' and, much later, ``Alice works at Globex''.
Asked where Alice works, the model should say Globex. Alice is the \emph{entity}, the person or thing that the fact is about, and Acme and Globex are the \emph{values}. Globex is the \emph{latest} or \emph{current} value.
Acme is \emph{stale}, or outdated, because a later value has replaced it. The repeated text ``Alice works at'' is a \emph{cue}: whenever it appears again, it can bring back what followed it before.

\textbf{Interference.} If Acme gets in the way of Globex, the interference is \emph{proactive}: an old memory disturbs a newer one. The reverse case, new memories that disturb old ones, is not our subject.

\textbf{Tokens and attention.} A model reads text as a sequence of \emph{tokens}, which are words or parts of words. It is a stack of layers, and each layer has several \emph{attention heads}; Qwen2.5-7B has 784 heads in total.
At every token, each head gives a score, called a \emph{logit}, to every token read so far. The softmax function turns these scores into positive weights that sum to one, the \emph{attention}. The head then passes on information from the earlier tokens in proportion to these weights. Lowering a logit
therefore makes the head look less at that token, and more at the others.

\textbf{Retrieval heads.} Some heads look back for repetitions. When the text reads ``Alice works at'' for the second time, they attend to ``Acme'', the token that followed these words the first time. They are known as induction heads \citep{olsson2022context}. We call them \emph{retrieval heads}, because they retrieve what a cue brought before.
This helps a model to continue a pattern, but it is harmful when the fact has changed.

\textbf{Surprisal.} The surprisal of a token is the negative logarithm of the probability that the model gave it before reading it. We measure it in \emph{nats}, the unit of the natural logarithm. A token with probability 0.05 has 3 nats; a token that the model was sure of has almost none. Rare names carry many nats, and words such as ``the'' few.

\textbf{Base model.} In this paper, the \emph{base} model is the published model without \rii{}. We always use the version that its makers trained to follow instructions, and compare a model with \rii{} to the same model without it.

\section{Related work}
\textbf{Interference in language models.} The test PI-LLM \citep{wang2025unable} showed that accuracy decays under repeated updates. This has since been
found in 39 models \citep{chattaraj2026remember}, and simple signals in the attention or in the output scores do not reveal which update is newest
\citep{qiao2026diagnosing}. MemoryAgentBench \citep{hu2025evaluating}, LongMemEval \citep{wu2024longmemeval}, BABILong
\citep{kuratov2024babilong} and StateBench \citep{petty2026statebench} test related failures in other settings.

\textbf{Remedies.} SleepGate \citep{xie2026learning} trains a forgetting gate inspired by sleep. \citet{guo2026context} move attention from old to current values; a program finds their positions in dialogues of a fixed format, and the heads are chosen with labeled data. To see what such knowledge would add, we also test an \emph{oracle}, a version of our method that is told where the stale values are (\cref{sec:mech}). \citet{shi2026mitigating} rewrite the input. \rii{} needs no training, positions, labels or changed input. ICF-Bench \citep{qian2026icf} tests whether models forget on request. Methods that save memory delete parts of the stored context \citep{zhang2023h2o, xiao2023efficient}. They also forget, but they choose what to delete by its age or by how much attention it received in total. Contrastive
decoding \citep{chuang2023dola} compares the outputs of two layers. It targets facts stored in the weights of the model, not in the context.
\citet{zhou2026positions} show that a method that hides positions should be tested against hiding random positions; \rii{} passes this test
(\cref{sec:controls}).

\textbf{Changing a trained model while it runs.} Activation steering adds a vector to the internal states of a model to change its behavior. On many inputs the change goes in the wrong direction, because small shifts along some directions have large effects \citep{azizi2026sharp}. Other methods act on the output:
COFT compares the next-token scores for a prompt with those for a masked copy, to reduce bias while the model reasons \citep{fayyazi2026coft}. \rii{} also leaves the weights as they are, but it changes attention scores, and it derives where to act from the text that is being read.

\textbf{Retrieval in transformers and in the brain.} Induction heads \citep{olsson2022context} and retrieval heads
\citep{wu2024retrieval} copy content from earlier in the text. We use them as a source of inhibition; switching
them off does not give the same effect (\cref{tab:controls}). \citet{li2026rif} use the term retrieval-induced forgetting for a \emph{failure} of language models.
We use the principle as a \emph{remedy}, and borrow its control logic, not a model of cortex.

\section{Retrieval-induced inhibition}\label{sec:method}
\rii{} has three steps: \emph{record} what the retrieval heads look at while reading, \emph{gate} out uninformative repetitions, and
\emph{inhibit} what remains. In the example, the retrieval heads look back at ``Acme'' when ``Alice works at'' appears for the second time. Step 1 records this look. Step 2 keeps it, because ``Alice'' is a rare and thus informative word. Step 3 lowers all later attention of these heads to ``Acme''.
Nothing looks back at ``Globex'' in this way, since the cue does not appear a third time, so ``Globex'' is not inhibited. \Cref{alg:rii} gives the full procedure.

\textbf{Notation.} A prompt is a token sequence $x_1,\dots,x_T$. Its first $n$ tokens are the \emph{context}; the rest is the question
and the generated answer. Attention head $h$ at position $s$ assigns weight $A_h[s,j]$ to each position $j\le s$. The weights are the
softmax of the logits $\ell_h[s,j]$ over $j$. The surprisal $u_s=-\log p(x_s\mid x_1,\dots,x_{s-1})$, in nats, measures how
unexpected token $x_s$ is to the base model. A \emph{cue} is any piece of text that occurs more than once, such as a key or a name.

\textbf{Finding the retrieval heads.} We give the model random sequences of tokens in which the same block is repeated, and score each head by how much a
repeated token attends to the token that followed its previous occurrence. The 16 heads with the highest score form the set $\mathcal{H}$. This
needs no task data and is done once per model (\cref{fig:heads} shows the chosen heads).

\textbf{Step 1: record.} The base model reads the context. At each position $s$ we store the mean attention of the retrieval heads,
\begin{equation}\label{eq:abar}
\bar a[s,j] \;=\; \frac{1}{|\mathcal{H}|}\sum_{h\in\mathcal{H}} A_h[s,j], \qquad j\le s\le n .
\end{equation}

\textbf{Step 2: gate.} Not every repetition matters: words such as ``the'' and ``is'' repeat constantly. We keep a retrieval only if an \emph{informative}
cue caused it, that is, a cue whose tokens are surprising enough. Let $m(s,e)\le 8$ be the number of tokens, counted backwards, on which the text ending at $s$ agrees with the text ending
at an earlier position $e$. The information in this match is the total surprisal of its tokens, and zero if $e<1$:
\begin{equation}\label{eq:info}
c(s,e) \;=\; \textstyle\sum_{i=0}^{m(s,e)-1} u_{s-i}.
\end{equation}
Position $j$ passes the gate if it lies at most $D$ tokens after the end $e$ of an earlier match that carries at least $\theta$ nats. This is where the old value of the cue stands:
\begin{equation}\label{eq:gate}
g[s,j] \;=\; \mathbf{1}\Big[\max_{0\le d<D}\, c(s,\,j-1-d)\;\ge\;\theta\Big].
\end{equation}
One more rule concerns the first four positions of a prompt. Heads send attention there when they have nothing better to look at, whatever these tokens are; such positions are called \emph{attention sinks} \citep{xiao2023efficient}. Attention that is taken away from a stale value could drain into them instead of going to the latest value. Our \emph{sink rule} lets them pass the gate
exactly when some other position does, so that they are inhibited too. On development data, which are kept apart from all test data, Llama models worked better without this rule, so we omit it there.

\textbf{Step 3: inhibit.} The \emph{trace} $I[t,j]$ is the gated attention that position $j$ has received before position $t$. The model
then reads the context a second time, and the trace, multiplied by a strength $\beta$, is subtracted from the logits of the same heads:
\begin{align}
I[t,j] &\;=\; \textstyle\sum_{s=1}^{\min(t-1,\,n)} g[s,j]\;\bar a[s,j], \label{eq:trace}\\
\ell_h[t,j] &\;\leftarrow\; \ell_h[t,j]-\beta\, I[t,j], \qquad h\in\mathcal{H}. \label{eq:inhibit}
\end{align}
The strength $\beta$ sets how strongly \rii{} acts; $\theta$, $D$ and the heads set where. Tokens of the question and the answer are inhibited by the trace but add nothing to it, so it
stays fixed after the context. We use $\beta=80$, $\theta=3$, $D=4$ and 16 heads for every model and task (\cref{tab:settings}).

\begin{algorithm}[t]
\caption{Retrieval-induced inhibition (\rii{})}\label{alg:rii}
\begin{algorithmic}[1]
\INPUT model $f$, heads $\mathcal{H}$, context $x_{1:n}$, questions $q_{1:Q}$
\INPUT strength $\beta=80$, threshold $\theta=3$, window $D=4$
\OUTPUT answers $y_{1:Q}$
\vspace{2pt}
\item[]\hspace{-1.2em}\phase{Record: read the context with the base model}
\STATE run $f$ on $x_{1:n}$; store $\bar a[s,j]$ and surprisal $u_s$
\vspace{2pt}
\item[]\hspace{-1.2em}\phase{Gate: keep what informative repeated cues retrieved}
\STATE $I[1,\cdot]\leftarrow 0$
\FOR{$s=1$ {\bfseries to} $n$}
\STATE $E\leftarrow\{\,e<s : c(s,e)\ge\theta\,\}$ \note{matching cues}
\STATE $J\leftarrow\{\,j\le s : j-1-d\in E,\ 0\le d<D\,\}$
\STATE $J\leftarrow J\cup S$ {\bfseries if} $J\not\subseteq S$ {\bfseries else} $\emptyset$ \note{sinks $S=\{1,..,4\}$}
\STATE $I[s{+}1,j]\leftarrow I[s,j]+\mathbf{1}[j\in J]\;\bar a[s,j]$ for all $j$
\ENDFOR
\vspace{2pt}
\item[]\hspace{-1.2em}\phase{Inhibit: read again, then answer}
\STATE run $f$ on $x_{1:n}$ with $\ell_h\leftarrow\ell_h-\beta I$ for all $h\in\mathcal{H}$,
\item[]\hspace{0.2em}and store its internal state $\mathcal{C}$
\FOR{$k=1$ {\bfseries to} $Q$}
\STATE $y_k\leftarrow$ answer $q_k$ from $\mathcal{C}$ with trace $I[n{+}1,\cdot]$
\ENDFOR
\end{algorithmic}
\end{algorithm}

\begin{table*}[t]
\caption{\textbf{\rii{} improves models across families and sizes.} The three tests are described in \cref{tab:tasks}. Accuracy (share of correct answers) of the base model and of the same model with \rii{}, and the difference
$\Delta$ on the same questions with its 95\% confidence interval. The better score is in bold where the interval excludes zero. \textcolor{jade}{\textbf{Green}}
differences are significant gains, \textcolor{plum}{\textbf{purple}} ones significant losses. In HotpotQA no fact changes; it measures side effects on ordinary
question answering, so values near zero are best. $^\ast$Without the sink rule. $^\S$Weights compressed to 4 bits. $^a$10 lists of updates (\emph{streams}) instead of 20.
$^b$Reply started with ``The current value of'', since the model otherwise rarely gives the answer format. $^c$Not the fixed method: the number of heads is chosen on artificial questions with known answers (\cref{app:heads}); HotpotQA on 250 questions. $^\dagger$Fails the check before use of \cref{sec:mech}: \rii{} is not recommended against interference in this model.}
\label{tab:main}
\centering\small\setlength{\tabcolsep}{5pt}\renewcommand{\arraystretch}{1.06}
\begin{tabular}{@{}l c>{\columncolor{jadebg}}c l c>{\columncolor{jadebg}}c l l@{}}
\toprule
& \multicolumn{3}{c}{\textbf{Changed facts} (FC-Fresh, 711 questions)} & \multicolumn{3}{c}{\textbf{Interference} (PI-LLM, 24 updates)} &
\textbf{Side effects} (HotpotQA)\\
\cmidrule(lr){2-4}\cmidrule(lr){5-7}\cmidrule(l){8-8}
Model & Base & \rii{} & $\Delta$ & Base & \rii{} & $\Delta$ & $\Delta$ exact match \\
\midrule
Qwen2.5-7B & .350 & \textbf{.588} & \up{+.238} \ci{.195}{.277} & .017 & \textbf{.733} & \up{+.715} \ci{.655}{.771} & \nsig{-.016} \ci{-.034}{.002} \\
Qwen2.5-14B & .644 & \textbf{.783} & \up{+.139} \ci{.115}{.173} & .097 & \textbf{.763} & \up{+.666} \ci{.618}{.713} & \nsig{-.002} \ci{-.015}{.011} \\
Qwen2.5-72B$^\S$ & .774 & \textbf{.842} & \up{+.069} \ci{.051}{.097} & .457 & \textbf{.664} & \up{+.208} \ci{.168}{.247} & \nsig{+.000} \ci{-.009}{.009} \\
Qwen3-8B & .115 & \textbf{.280} & \up{+.165} \ci{.142}{.186} & .171 & \textbf{.715} & \up{+.545} \ci{.452}{.627} & \down{-.029} \ci{-.045}{-.013} \\
Qwen3-30B-A3B & .056 & \textbf{.198} & \up{+.142} \ci{.100}{.188} & .239 & \textbf{.561} & \up{+.322} \ci{.143}{.480}$^a$ & \nsig{+.001} \ci{-.011}{.013} \\
\addlinespace[2pt]
Mistral-7B & .208 & \textbf{.692} & \up{+.484} \ci{.435}{.526} & .012 & \textbf{.085} & \up{+.073} \ci{.003}{.161} & \nsig{-.010} \ci{-.025}{.005} \\
\addlinespace[2pt]
Llama-3.1-8B$^\ast$ & .481 & \textbf{.792} & \up{+.311} \ci{.266}{.359} & .018 & \textbf{.110} & \up{+.091} \ci{.039}{.145} & \nsig{+.000} \ci{-.011}{.010} \\
Llama-3.3-70B$^{\ast\S}$ & .705 & \textbf{.842} & \up{+.138} \ci{.107}{.170} & .196 & \textbf{.370} & \up{+.174} \ci{.115}{.241}$^a$ & \nsig{+.005} \ci{-.002}{.012} \\
\addlinespace[2pt]
Gemma-3-12B & .854 & .880 & \nsig{+.027} \ci{-.003}{.060} & .128 & \textbf{.526} & \up{+.398} \ci{.174}{.617}$^a$ & \nsig{-.005} \ci{-.019}{.009} \\
Gemma-3-27B & .550 & \textbf{.660} & \up{+.110} \ci{.090}{.129} & .202 & \textbf{.776} & \up{+.574} \ci{.489}{.659}$^a$ & \nsig{+.000} \ci{-.010}{.010} \\
\midrule
\multicolumn{8}{@{}l}{\emph{Newest models, added after the method was fixed}}\\
gpt-oss-20b$^\dagger$ & .350 & \textbf{.444} & \up{+.094} \ci{.055}{.138} & .098 & .072 & \nsig{-.026} \ci{-.098}{.043}$^{a,b}$ & \nsig{-.001} \ci{-.017}{.015} \\
Muse-Glimmer-30B & .661 & .662 & \nsig{+.001} \ci{-.034}{.042} & .400 & .515 & \nsig{+.115} \ci{-.052}{.246}$^a$ & \nsig{+.005} \ci{-.005}{.016} \\
\quad\emph{8 calibrated heads}$^c$ & .661 & \textbf{.826} & \up{+.165} \ci{.142}{.191} & .400 & \textbf{.772} & \up{+.372} \ci{.283}{.483}$^a$ & \nsig{+.012} \ci{-.004}{.032} \\
Qwen3.8-27B$^\dagger$ & .911 & .890 & \nsig{-.021} \ci{-.041}{.000} & .426 & .326 & \nsig{-.100} \ci{-.239}{.074}$^a$ & \nsig{-.002} \ci{-.013}{.009} \\
Gemma-4-31B$^\dagger$ & \textbf{1.000} & .994 & \down{-.006} \ci{-.010}{-.001} & .530 & .593 & \nsig{+.063} \ci{-.015}{.146}$^a$ & \nsig{-.002} \ci{-.013}{.009} \\
\bottomrule
\end{tabular}
\end{table*}
\textbf{Cost.} The trace at position $t$ depends only on earlier positions, so \rii{} never looks ahead. The model reads a context twice instead of once. Its internal state is then stored (the \emph{cache}), and any number of questions
can be answered from it without reading the context again (time and memory: \cref{tab:fast}).

\textbf{Why the latest value is spared.} \rii{} is never told which value is current. It does not need to be: a value can only be
retrieved by a \emph{later} mention of its cue, and the latest value has none.
\begin{proposition}[Latest-value exemption]\label{prop:exempt}
Let a cue occur $k$ times in the context, and let $v_i$ be the value that follows its $i$-th occurrence. Assume that (A) every position
$s$ with $g[s,j]=1$ for a token $j$ of some $v_i$ lies in a later occurrence of the same cue; in words, only the cue itself brings its values back. Then the final trace on $v_k$ is zero, and
the trace on $v_i$ comes only from the $k-i$ later occurrences.
\end{proposition}
\begin{proof}
By (A), a position $s$ that adds to the trace of $v_i$ lies in an occurrence $m>i$. For $i=k$ there is no such occurrence in the
context, and positions after the context add nothing.
\end{proof}
Inhibition then only shifts attention toward the latest value.

\textbf{When the condition does not hold.} In real text, (A) holds only approximately. We can still say exactly how \rii{} moves the balance between the latest and the stale values. Let $o$ be the attention to the latest value divided by the attention to all stale values together, without \rii{}, and $o'$ the same ratio with \rii{}. If $o>1$, the latest value \emph{leads}. For the same logits,
\begin{equation}\log o'=\log o+\delta,\quad \delta=\log\frac{\langle e^{-\beta I}\rangle_{\text{latest}}}{\langle e^{-\beta I}\rangle_{\text{stale}}},\label{eq:margin}\end{equation}
where $\langle\cdot\rangle$ averages over the tokens of the value or values, weighted by their attention (\cref{app:margin}). The latest value leads once the shift $\delta$ exceeds the head start $-\log o$ of the stale values. We test this on PI-LLM. From the attention \emph{without} \rii{} and the trace, we compute for each head what \rii{} should do, and add up the 16 heads. This predicts for 91\% of the questions, averaged over 14 models, whether the latest value leads with \rii{}. The best simpler rule, a fitted cut-off on the trace, reaches 78\%. If both outcomes (leads or not) count equally, the prediction is right in 90\% and the simpler rule in 64\% (\cref{tab:margin}). The rule is about attention: it does not tell which answers become correct.

\textbf{Which stale values are inhibited most?} Older values can collect trace from more later mentions, and in practice the first value collects the most (\cref{fig:teaser}a, bottom). In several models it is also the most frequent wrong answer (\cref{fig:answers}). Across six models, the latest values receive at most 0.0004 of
the total trace, against 0.459 to 0.506 for stale values; the rest falls on keys and other text. Assumption (A) can fail when two cues share informative text. For example, ``Bob works at'' shares ``works at'' with the facts about Alice. This causes the side effect in \cref{sec:cost}.

\section{Experimental setup}\label{sec:setup}
\textbf{Tests.} \Cref{tab:tasks} describes every test. The two main ones are these. \emph{PI-LLM} \citep{wang2025unable} is a list of ``key: value'' entries for 46 keys in mixed order. Each such list is a \emph{stream}. Unless we say otherwise, every key gets 24 values, which we call 24 updates. Accuracy is the share of
keys for which the model reports the latest value. \emph{FC-Fresh} asks questions about revised facts in plain sentences. FC stands for \emph{fact consolidation}, the name of this task in MemoryAgentBench \citep{hu2025evaluating}. We built it from the
facts of that benchmark and the question templates of MQuAKE \citep{zhong2023mquake}. Its test set has 9 contexts
with 711 questions about \emph{changed} facts, 189 about \emph{unchanged} facts, which are stated once, and 47 about \emph{re-mentioned} facts, which are stated again without
change. The last two kinds show what \rii{} costs.

\begin{table*}[t]
\caption{\textbf{The tests in this paper.} In all of them the model reads a text and then answers questions about it.}\label{tab:tasks}
\centering\small\renewcommand{\arraystretch}{1.08}
\begin{tabularx}{\textwidth}{@{}l >{\raggedright\arraybackslash}X >{\raggedright\arraybackslash}X@{}}
\toprule
Test & What the model reads & What it is asked \\
\midrule
PI-LLM \citep{wang2025unable} & entries such as ``fruit: apple; city: Oslo; fruit: pear'', with many values per key & the latest value of every key \\\addlinespace[2.5pt]
FC-Fresh (ours) & numbered facts, some of them replaced later: ``Ulysses S.\ Grant was born in the city of Lincoln'' & the value that holds at the end; also facts that never changed \\\addlinespace[2.5pt]
FC-Para (ours) & the same, but every update uses other words: ``Omaha is the birthplace of Ulysses S.\ Grant'' & the same questions \\\addlinespace[2.5pt]
FC-Mix (ours) & facts about 24 people, who are named again either by an update or by a new, unrelated fact & current city, employer or language of a person \\\addlinespace[2.5pt]
MemoryAgentBench \citep{hu2025evaluating} & numbered facts with contradictions; the later fact holds & questions that need one fact (single-hop) or several (multi-hop) \\\addlinespace[2.5pt]
StateBench \citep{petty2026statebench} & texts, tables or code in which variables get new values & the final value of a variable, from five options \\\addlinespace[2.5pt]
BABILong \citep{kuratov2024babilong} & short sentences about people who move between places, hidden in long book text & where a person is \\\addlinespace[2.5pt]
MemConflict \citep{tao2026memconflict} & long chats between a user and an assistant & facts that changed, and preferences that still hold \\\addlinespace[2.5pt]
OAKS-Novel \citep{kim2026oaks} & novels, in which the state of affairs changes with the story & the state at the current point \\\addlinespace[2.5pt]
LongMemEval \citep{wu2024longmemeval} & a history of earlier chats & facts mentioned in earlier chats \\\addlinespace[2.5pt]
HotpotQA \citep{yang2018hotpotqa} & paragraphs from Wikipedia; nothing changes & ordinary questions; shows side effects \\
\bottomrule
\end{tabularx}
\end{table*}

\textbf{Scoring.} The model gets the same prompt with and without \rii{} and always writes its most likely next token (\emph{greedy} decoding), so there is no randomness in the answers. On PI-LLM, an answer must equal
the latest value. On FC-Fresh, it must contain the correct one, as in MemoryAgentBench. On HotpotQA, we report \emph{exact match}, the share of answers that equal the reference answer, over 1{,}000
questions per model.

\begin{figure}[t]
\centering\includegraphics[width=\columnwidth]{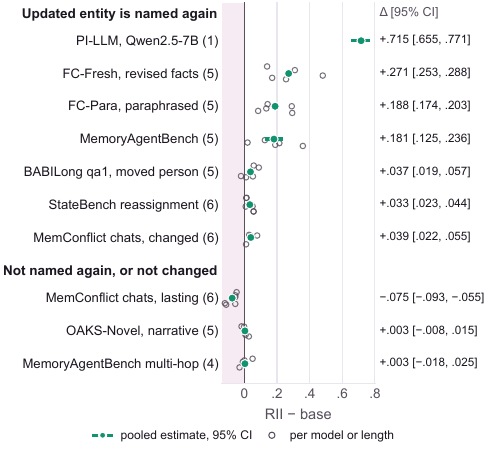}
\caption{\textbf{\rii{} helps when the updated entity is named again.} Gain over the base model with 95\% confidence intervals (CI); the tests are described in \cref{tab:tasks}.
In parentheses: number of models, or of pairs of model and text length, in the average (open dots). BABILong qa1 is the first task of that benchmark.}\label{fig:scope}
\end{figure}
\begin{figure}[t]
\centering\includegraphics[width=\columnwidth]{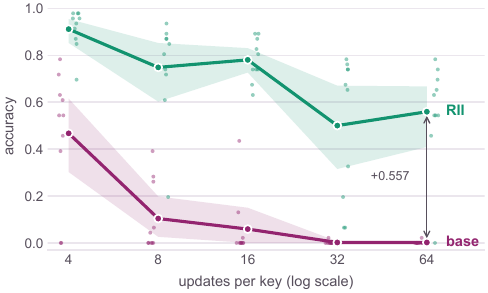}
\caption{\textbf{\rii{} helps at every level of interference.} Accuracy of Qwen2.5-7B on PI-LLM as the number of updates per key grows.
Dots: the 10 streams per level. Lines: means. Bands: 95\% confidence intervals.}\label{fig:dose}
\end{figure}
\textbf{Models.} Names such as 7B give the number of parameters in billions. We first test ten models that are trained to follow instructions: Qwen2.5-7B, 14B and 72B \citep{qwen2025qwen25}, Qwen3-8B and the
larger Qwen3-30B-A3B, a mixture-of-experts model that uses only some of its parameters for each token \citep{yang2025qwen3}, Mistral-7B \citep{jiang2023mistral}, Llama-3.1-8B and Llama-3.3-70B
\citep{grattafiori2024llama}, and Gemma-3-12B and 27B \citep{gemma2025gemma3}. The weights of the 70B and 72B models are compressed to 4 bits per number
\citep{lin2023awq}, so that they fit on our GPUs. Four newer models were added after the method was fixed: gpt-oss-20b \citep{openai2025gptoss}, Muse-Glimmer-30B
\citep{muse2026glimmer}, Qwen3.8-27B \citep{qwen2026qwen38} and Gemma-4-31B \citep{gemma2026gemma4}. The base model always runs the same code with \rii{} switched off. All models answer directly, without writing out their reasoning first, except in \cref{app:think}.

\textbf{Statistics.} All design choices were made on \emph{development data}, which are separate from the test data. The method, its settings and the analysis were fixed
before each test run; analyses added after we had seen results are marked as such. A \emph{gain} is accuracy with \rii{} minus accuracy of the base model on the same questions. Brackets give its 95\% confidence interval. We obtain it with the bootstrap: we draw whole contexts or streams at random with replacement, 10{,}000 times, and recompute the gain each time.
We call a difference \emph{significant} if this interval excludes zero. The code, and a log of every experiment including the failures, are at \url{https://github.com/AryaFayyazi/RII}.

\section{Results}\label{sec:results}
\Cref{fig:scope} summarizes the results. \rii{} helps on every benchmark in which an update names the changed entity again. We first look
at interference, then at revised facts, and then compare \rii{} with other ways to forget.

\begin{table*}[t]
\caption{\textbf{\rii{} gains most on changed facts and keeps nearly all unchanged ones.} Qwen2.5-7B, the same 947 FC-Fresh questions for every method. \rii{} gain: paired difference on changed facts;
\textcolor{jade}{\textbf{green}} means its 95\% confidence interval excludes zero. Best FC-Fresh value per column in bold. PI-LLM (24 updates): each
method and \rii{} on the same 10 or 20 streams; the streams differ between rows. \Cref{sec:controls} explains the methods.}
\label{tab:controls}
\centering\small\setlength{\tabcolsep}{4.7pt}\renewcommand{\arraystretch}{1.04}
\begin{tabular}{@{}l ccc l c>{\columncolor{jadebg}}c@{}}
\toprule
& \multicolumn{3}{c}{\textbf{FC-Fresh accuracy}} & & \multicolumn{2}{c@{}}{\textbf{PI-LLM accuracy}} \\
\cmidrule(lr){2-4}\cmidrule(l){6-7}
Method & Changed & Unchanged & Re-mentioned & \rii{} gain on changed facts & Method & \rii{} \\
\midrule
Base model & .350 & \textbf{1.00} & \textbf{.979} & \up{+.238} \ci{.195}{.277} & .017 & \textbf{.733} \\
\addlinespace[1pt]\multicolumn{7}{@{}l}{\grp{Published training-free methods}}\\
\quad H2O cache eviction \citep{zhang2023h2o} & .347 & .720 & .745 & \up{+.241} \ci{.179}{.302} & .000 & \textbf{.621} \\
\quad DoLa decoding \citep{chuang2023dola} & .352 & \textbf{1.00} & .936 & \up{+.236} \ci{.191}{.278} & .015 & \textbf{.621} \\
\addlinespace[1pt]\multicolumn{7}{@{}l}{\grp{Forgetting by age or position}}\\
\quad Recency bias in every head & .312 & .751 & .766 & \up{+.276} \ci{.238}{.312} & .138 & \textbf{.611} \\
\quad Sliding window, 4096 tokens & .577 & .661 & .532 & \nsig{+.011} \ci{-.023}{.042} & .090 & \textbf{.611} \\
\addlinespace[1pt]\multicolumn{7}{@{}l}{\grp{Same 16 heads, simpler signal than their attention}}\\
\quad Count of earlier cue matches & .443 & .931 & .723 & \up{+.145} \ci{.107}{.184} & .330 & \textbf{.715} \\
\quad Recency & .402 & .915 & .681 & \up{+.186} \ci{.148}{.222} & .378 & \textbf{.715} \\
\quad Recency, first tokens exempt & .487 & .989 & .830 & \up{+.101} \ci{.072}{.128} & .157 & \textbf{.715} \\
\addlinespace[1pt]\multicolumn{7}{@{}l}{\grp{Same machinery, one part changed}}\\
\quad Retrieval heads switched off & .259 & .794 & .745 & \up{+.329} \ci{.269}{.378} & .000 & \textbf{.611} \\
\quad Trace from 16 random heads & .349 & \textbf{1.00} & .936 & \up{+.239} \ci{.191}{.281} & .024 & \textbf{.630} \\
\quad Trace moved to random positions & .451 & .974 & .872 & \up{+.136} \ci{.098}{.165} & .196 & \textbf{.630} \\
\addlinespace[1pt]\midrule
\rowcolor{jadebg}\textbf{\rii{} (ours)} & \textbf{.588} & .989 & .830 & \textit{\textcolor{ink2}{reference}} & \multicolumn{2}{c@{}}{\textit{\textcolor{ink2}{reference}}} \\
 
\bottomrule
\end{tabular}
\end{table*}
\begin{figure*}[t]
\centering\includegraphics[width=\textwidth]{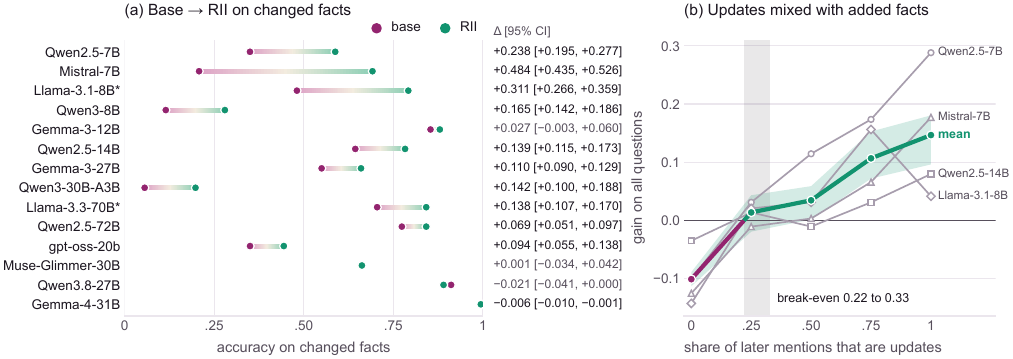}
\caption{\textbf{Most models gain on changed facts, if later mentions often are updates.} (a) Base model $\to$ \rii{} on the 711 changed-fact questions
of FC-Fresh, with the paired difference and its 95\% confidence interval. (b) FC-Mix: people are named again, either by an update or by an added fact. Gain over all questions for four models and their mean (95\% interval). Grey strip: the \emph{break-even} share, at which \rii{} neither gains nor loses, for three ways to draw the curve (\cref{app:mix}). $^\ast$Without the sink rule.}\label{fig:fc}
\end{figure*}
\subsection{\rii{} reduces proactive interference}
With 24 updates per key, Qwen2.5-7B almost never reports the current value: its accuracy is 0.017. \rii{} raises it to 0.733 and
improves all 20 test streams (\cref{tab:main}). The gain is also large for the other Qwen2.5, Qwen3 and Gemma-3 models ($0.208$ to $0.666$); at 72B, \rii{} improves every stream. The
gain is smaller for Mistral and Llama; \cref{sec:mech} explains why. Three of the four newest models do not gain; they are the ones that our check flags before use (\cref{sec:mech}). The fourth, Muse-Glimmer-30B, gains $0.115$, but not significantly. With 8 instead of 16 heads, a number chosen on artificial contexts with known answers (\cref{app:heads}), it gains $0.372$.

\Cref{fig:dose} varies the interference, that is, the number of updates per key. \rii{} raises accuracy from 0.467 to 0.911 with 4 updates per key and from 0.002 to 0.559 with 64. Accuracy still declines at about the same rate.

\textbf{Which value does the model report?} Qwen2.5-7B, Mistral-7B
and Llama-3.1-8B often repeat the \emph{first} value of a key, in 30\% to 61\% of all answers; the others most often give the value just
before the latest (\cref{fig:answers}). \rii{} makes outdated answers rarer in 13 of 14 models, for example from 0.937 to 0.222
for Qwen2.5-7B; they rise only for Qwen3.8-27B, one of the flagged models.

\subsection{\rii{} improves answers about revised facts}
\textbf{Changed facts.} \rii{} improves nine of ten models on FC-Fresh, by 0.07 to 0.48 (\cref{fig:fc}). Each of the nine gains in all 9 contexts; if \rii{} had no effect, this would happen by chance with probability 0.002 (one-sided sign test). Over all 947 questions, including unchanged and re-mentioned facts, the nine gain 0.05 to 0.36. Gemma-3-12B, Qwen3.8-27B and Gemma-4-31B already answer 0.854 to 1.000 of the changed-fact questions correctly, which leaves little room.
Of the remaining two models, gpt-oss-20b gains $0.094$ \ci{0.055}{0.138} and Muse-Glimmer-30B gains only with its 8 calibrated heads ($0.165$).

\textbf{Paraphrased updates.} In FC-Para, every update is rewritten without
any content word of the original sentence, apart from names. For example, ``Ulysses S.\ Grant was born in the city of Lincoln'' is followed by ``Omaha is
the birthplace of Ulysses S.\ Grant''. \rii{} still gains $0.188$ \ci{0.174}{0.203} over the first five models and improves each of them
(\cref{tab:general}). It also gains on Gemma-3-12B, gpt-oss-20b and Gemma-4-31B, so in eight of ten models; Muse-Glimmer-30B and Qwen3.8-27B lose $0.042$ and $0.038$ (Muse gains $0.077$ with 8 heads). Outdated answers become rarer in all eight; for Llama-3.1-8B they fall from 54\% to 23\%. Only the name of the
entity needs to recur (\cref{fig:names}).

\begin{table*}[t]
\caption{\textbf{The gains hold for paraphrased updates in most models and on a third-party benchmark.} FC-Para: accuracy on the 711 changed-fact
questions, and how often the model gives the outdated answer (lower is better). StateBench: accuracy on 480 questions about reassigned
variables. Colors and bold as in \cref{tab:main}. $^\ast$Without the sink rule. $^c$360 StateBench questions of up to 8{,}000 tokens. $^\dagger$Fails the check before use (\cref{sec:mech}).}
\label{tab:general}
\centering\small\setlength{\tabcolsep}{6pt}\renewcommand{\arraystretch}{1.06}
\begin{tabular}{@{}l c>{\columncolor{jadebg}}c l c>{\columncolor{jadebg}}c c>{\columncolor{jadebg}}c l@{}}
\toprule
& \multicolumn{3}{c}{\textbf{Paraphrased updates} (FC-Para)} & \multicolumn{2}{c}{\textbf{Outdated answers}} & \multicolumn{3}{c}{\textbf{Reassigned variables} (StateBench)} \\
\cmidrule(lr){2-4}\cmidrule(lr){5-6}\cmidrule(l){7-9}
Model & Base & \rii{} & $\Delta$ & Base & \rii{} & Base & \rii{} & $\Delta$ \\
\midrule
Qwen2.5-7B & .222 & \textbf{.364} & \up{+.142} \ci{.111}{.173} & .761 & \textbf{.558} & .752 & \textbf{.802} & \up{+.050} \ci{.022}{.079} \\
Qwen2.5-14B & .380 & \textbf{.513} & \up{+.134} \ci{.103}{.166} & .609 & \textbf{.450} & .823 & .831 & \nsig{+.008} \ci{-.013}{.030} \\
Qwen3-8B & .127 & \textbf{.211} & \up{+.084} \ci{.072}{.096} & .847 & \textbf{.759} & .806 & .819 & \nsig{+.013} \ci{-.011}{.036} \\
Mistral-7B & .338 & \textbf{.627} & \up{+.290} \ci{.256}{.323} & .634 & \textbf{.323} & .777 & \textbf{.833} & \up{+.056} \ci{.024}{.089} \\
Llama-3.1-8B$^\ast$ & .433 & \textbf{.726} & \up{+.293} \ci{.248}{.333} & .540 & \textbf{.233} & .704 & \textbf{.760} & \up{+.056} \ci{.032}{.082} \\
Gemma-3-12B$^c$ & .530 & \textbf{.609} & \up{+.079} \ci{.034}{.118} & .446 & \textbf{.325} & .906 & .917 & \nsig{+.011} \ci{-.003}{.027} \\
\midrule
\multicolumn{9}{@{}l}{\emph{Newest models, added after the method was fixed}}\\
gpt-oss-20b$^{c\dagger}$ & .167 & \textbf{.260} & \up{+.093} \ci{.066}{.120} & .688 & \textbf{.586} & .542 & .517 & \nsig{-.025} \ci{-.070}{.020} \\
Muse-Glimmer-30B$^c$ & \textbf{.481} & .439 & \down{-.042} \ci{-.077}{-.006} & .513 & .543 & .947 & .950 & \nsig{+.003} \ci{-.008}{.017} \\
Qwen3.8-27B$^{c\dagger}$ & \textbf{.460} & .422 & \down{-.038} \ci{-.066}{-.010} & .381 & .408 & \textbf{.964} & .953 & \down{-.011} \ci{-.023}{-.003} \\
Gemma-4-31B$^{c\dagger}$ & .820 & \textbf{.879} & \up{+.059} \ci{.028}{.093} & .181 & \textbf{.120} & \textbf{.825} & .783 & \down{-.042} \ci{-.074}{-.011} \\
 
\bottomrule
\end{tabular}
\end{table*}
\textbf{Third-party benchmarks.} The gains carry over to tests we did not design (\cref{fig:scope}). On MemoryAgentBench, \rii{} gains
$0.181$ \ci{0.125}{0.236} on contradictions that a single fact resolves. On StateBench, which tracks reassigned variables, it
raises accuracy over six models by $0.033$ \ci{0.023}{0.044}, to 0.823, and none of the six loses. Of the newer models, two of the flagged ones lose $0.011$ and $0.042$. On BABILong, it gains $0.037$
\ci{0.019}{0.057}. In MemConflict chats, where a user's city, work and partner change, it gains $0.039$ \ci{0.022}{0.055} over six models, but it loses more on preferences that still hold (\cref{sec:cost}).

\begin{figure*}[t]
\centering\includegraphics[width=\textwidth]{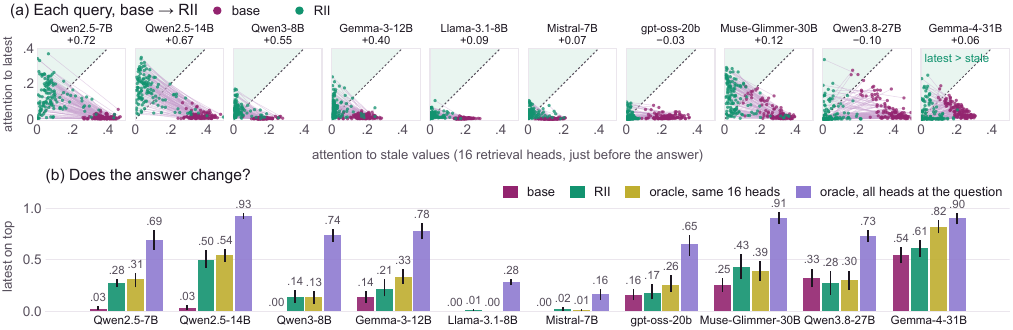}
\caption{\textbf{Inhibition redirects the heads that carry the stale answer.} Ten models, 128 queries each, with their PI-LLM gain. A query asks for the current value of one key. (a) Attention
from the 16 retrieval heads to stale values and to the latest value for each query, with the base model (purple) and \rii{} (green). Above the diagonal,
the latest value gets more. (b) How often the most likely next token begins the latest value. The two oracles are told which positions are
stale, which no real method knows. They inhibit these positions in the same 16 heads, or in all heads while the model reads the question. Whiskers: 95\% confidence
intervals.}\label{fig:mech}
\end{figure*}
\subsection{\rii{} outperforms alternative ways to forget}\label{sec:controls}
\textbf{Published methods.} H2O \citep{zhang2023h2o} deletes from the stored context the tokens that have received the least attention in total. DoLa
\citep{chuang2023dola} compares the next-token scores of the final layer with those of an earlier one and prefers what the final layer adds. Over three models, \rii{} beats them by $0.390$
\ci{0.361}{0.418} and $0.338$ \ci{0.314}{0.360} on changed facts, and neither reduces interference (\cref{fig:base}). H2O removes
the wrong content: stale values were attended often, so they are kept.

\textbf{Forgetting by age.} A sliding window, in which the model sees only the last 4{,}096 tokens, matches \rii{} on changed facts, but it forgets a third of the unchanged ones
(\cref{tab:controls}). A recency bias, which lowers attention to a token the further back it is, lowers accuracy on both kinds of facts when it acts in all heads. Listing the newest facts first lowers accuracy on changed facts to 0.257.

\textbf{Is attention needed to find what to forget?} We keep the 16 heads and replace the trace by a simpler signal, tuned on
development data: the distance to the token (a recency penalty), or the number of times its cue has been matched before. On changed facts \rii{} beats both, by at least $0.101$ and by $0.145$ on
Qwen2.5-7B, and by $0.316$ and $0.090$ on Llama-3.1-8B. On PI-LLM it beats both on Qwen2.5-7B ($0.715$ against at most $0.378$ and $0.330$), but not on
Llama-3.1-8B, where recency reaches $0.333$, counting $0.222$ and \rii{} $0.091$. There, recency costs $0.153$ on unchanged facts and \rii{} nothing.

\textbf{Rewriting the context first.} The model can also write a clean state, with only the newest facts, and answer from that. Over five models, this scores $0.361$
\ci{0.314}{0.414} below \rii{} on changed facts and $0.093$ below no intervention, because the models mostly copy the outdated facts. It takes 223 to 469\,s per context, \rii{} 2 to 3\,s (\cref{app:rewrite}).

\textbf{Which part of \rii{} matters?} We change one part at a time. Building the trace from 16 random heads gives no gain, neither on changed facts (0.349, against 0.588 for \rii{}) nor on PI-LLM (0.024 against 0.630). Removing the gate costs Qwen2.5-7B $0.162$ on changed facts and breaks the output of Llama-3.1-8B. Leaving out the sink rule lowers accuracy in eight of eleven other models, by up to $0.219$ on changed facts, and helps none of them significantly (\cref{app:heads}). Inhibiting only during the answer keeps the full gain in Qwen2.5-7B; Llama-3.1-8B also needs it while reading (\cref{app:heads}). Moving the same trace to random positions
loses about 80\% of the gain on PI-LLM, averaged over two models. On changed facts it keeps about 59\%; so only the remaining 41\% of that gain comes from aiming at what the heads retrieved, and the larger part does not depend on which positions receive the trace.

\textbf{Prompting.} Telling the model that only the last update counts adds $0.070$ on PI-LLM over four models. \rii{} beats this
instruction by $0.353$ \ci{0.273}{0.433}, and the two combine well: added to the instruction, \rii{} gains $0.546$ \ci{0.465}{0.616}.

\subsection{\rii{} is robust, and its cost grows with length}\label{sec:robust}
\textbf{Settings.} \Cref{fig:grid} halves or doubles the strength $\beta$ and moves the cue
threshold $\theta$ between 2 and 4 nats. The gain stays significant on both tasks in all eight combinations. More than 16 heads often raise the gain further, but also the side effects (\cref{app:heads}).

\textbf{Cost.} Reading a context with \rii{} takes 2.4 times as long as without it at 4{,}000 tokens and 3.1 times at 100{,}000. Writing the answer takes 1.1 to 1.3 times as long, and memory grows by at most 4.1\,GiB (\cref{tab:fast}). The trace is computed once per context and reused for every question.
An alternative is to let the model write out its reasoning before it answers. For Qwen3-8B, \rii{} reaches $0.333$ on changed facts in 4.8\,s per question; reasoning reaches $0.111$ in the same time, and $0.861$ in 11.7\,s (\cref{app:think}).

\section{Why it works}\label{sec:mech}
To see what \rii{} does inside a model, we use a \emph{probe}. We give the model a PI-LLM stream and ask for one key only. We write the start of the reply, ``The current value of $\langle$key$\rangle$ is'', and stop just before the value. Then we look at the retrieval heads and at
the most likely next token. Scores of the probe do not compare with PI-LLM accuracy, for which the model reports all 46 keys in one reply.

\textbf{The heads look at stale values.} In the base models, 13\% to 39\% of the retrieval heads' attention goes to stale values and at
most 5\% to the latest one. \rii{} cuts the attention to stale values by 76\% to 91\% in every model (\cref{fig:mech}a). The latest value
then gets more attention than all stale ones together for most queries in seven of ten models, and for 26\% to 34\% of the queries in the other three.

\textbf{These heads carry part of the stale answer.} Suppose that an \emph{oracle} tells us which positions are stale. This is not a usable method, but it shows what perfect knowledge would give. We inhibit these positions in the same 16
heads. The share of queries whose most likely token is correct then rises by $0.188$ \ci{0.169}{0.206}. \rii{} has no such labels,
yet it reaches 88\% to 106\% of the oracle's gain on the three Qwen models (\cref{fig:mech}b).

\textbf{The heads explain the differences between families.} On Mistral, Llama-3.1-8B and Qwen3.8-27B, even this oracle gains almost nothing. \rii{}
finds the right positions in these models too, but other heads must also carry the stale value.

\textbf{The principle holds in every model.} If the oracle inhibits stale positions in all heads, the latest value becomes the top token
more often in all ten models, by 0.162 to 0.892 (\cref{fig:mech}b). The models differ only in how much of this gain \rii{} captures. Its gain on
the probe ranks the PI-LLM gains of the ten models well (rank correlation $\rho=0.87$, where 1 is a perfect match; computed after seeing the results).

\begin{figure}[t]
\centering
\includegraphics[width=\columnwidth]{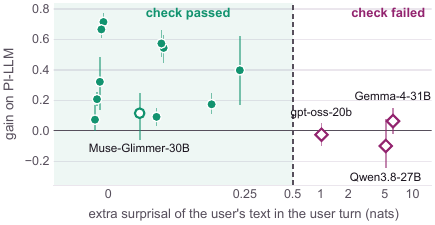}
\caption{\textbf{A check before use.} Each point is a model. Gain on PI-LLM against the extra surprisal of a text when it stands in the user's turn instead of the model's own (log scale above 0.3). Bars: 95\% intervals, open if they include zero. The threshold was fixed before nine of the eleven models on its left were measured.}\label{fig:check}
\end{figure}
\textbf{A check before use.} In Gemma-4-31B and gpt-oss-20b, the oracle in the same 16 heads gains $0.276$ and $0.100$, but \rii{} only
$0.065$ and $0.017$: here the trace itself is wrong. The gate treats a token as a cue only if the model finds it surprising. Gemma-4-31B,
Qwen3.8-27B and gpt-oss-20b give even the colons and separators of a key-value list 2 to 17 nats; Qwen3-8B gives them almost none. The
trace then marks 87\% to 100\% of the \emph{current} values, against at most 11\% in the other eleven models, and \rii{} suppresses the
right answer too. The cause lies in the chat format. Chat models read a dialogue in \emph{turns}, some written by the user and some by the model, and are usually trained to predict only their own. The context stands in the user's turn, and there these three models find even predictable text surprising.
This can be seen without labels: we compare the mean surprisal of the same text in the user's turn and
in the model's own turn. The model fails the check if this gap exceeds 0.5 nats per token (protocol in \cref{app:details}). It is at most 0.24 in eleven models and 1.03 to 6.11 in these three (\cref{fig:check}). We found the
check after the first failures. All nine models of \cref{tab:main} measured afterwards passed it, and it flagged Gemma-4-31B before its
test data existed. Passing does not guarantee a gain with 16 heads, as Muse-Glimmer-30B shows.

\section{Side effects and limitations}\label{sec:cost}
\textbf{Side effects.} \rii{} can also suppress facts that did not change. Questions about entities that are never mentioned again are
almost unaffected ($-0.011$ for Qwen2.5-7B). But when a fact is re-mentioned without change, or shares its relation (such as ``was born in'') with facts that did
change, smaller models lose between $0.119$ and $0.149$, usually by answering with another entity's value for the same relation. On BABILong, questions about people who did not move lose $0.030$. At 70B and 72B, unchanged facts lose only $0.011$ and $0.005$. On HotpotQA, only Qwen3-8B loses significantly ($-0.029$). gpt-oss-20b, which fails the check, loses more elsewhere: $0.106$ on StateBench variables that never change.

\textbf{Chats.} The same effect limits \rii{} in long chats. Users in MemConflict also state several similar preferences, one per situation, that all stay true. There, \rii{} loses $0.075$ \ci{0.055}{0.093}, and over all questions nothing is gained
($-0.012$ \ci{-0.029}{0.005}; \cref{app:chat}). Less interference is thus not the same as a better chat memory, and we do not recommend \rii{} for chats with many similar facts that stay valid.

\textbf{Does a repeated mention always mean a change?} No, and \rii{} cannot tell an update from an added fact about the same entity.
In FC-Mix, each person is named three more times, by updates or by new kinds of facts (\cref{fig:fc}b). Over four models, \rii{} costs $0.101$ \ci{0.089}{0.113} if none of these mentions is an update and gains $0.147$
\ci{0.096}{0.181} if all are. It breaks even when between $0.22$ and $0.33$ of them are updates, depending on the assumed curve. This share is specific to our test. In two small models, an oracle that inhibits only outdated facts keeps the gain without the loss (\cref{app:mix}).
If facts are only repeated, no model loses more than $0.033$. \rii{} thus suits settings in which a repeated cue often announces an update.

\textbf{Limitations.} \rii{} needs the changed entity to be named again; in novels, where the changed state is not named again (OAKS-Novel), it has no effect. It is made for direct answers: with full reasoning, models resolve about 90\% of changed facts by themselves and \rii{} does not help (\cref{app:think}). It gives no reliable gain on questions that combine several facts, on LongMemEval, or on MemoryAgentBench with 32{,}000 tokens; Llama-3.1-8B loses $0.028$ on novels of 100{,}000 tokens. The largest gains are on controlled contexts; on StateBench, BABILong and MemConflict they are only $0.033$ to $0.039$. FC-Fresh has only 9 test contexts, so its intervals are approximate.
Three models fail the check of \cref{sec:mech}; reading the surprisal in the model's own turn did not repair them without losses. We did not test models above 72B.

\section{Conclusion}
Human memory keeps itself current by suppressing what a cue brings back by mistake. Inspired by this principle, \rii{} inhibits what a language model's own heads
retrieved from its context, without training. It strongly reduces interference in Qwen2.5, Qwen3 and Gemma-3, and improves answers about revised facts in ten of fourteen models. It works because the heads that retrieve outdated content also help produce
the outdated answer, and a check that needs no labels flags in advance the models in which it does not.

\section*{Impact Statement}
This work aims to make language models more reliable when facts in their context change, as in agent memories, records and long
dialogues. \rii{} changes attention, not stored content. It does not delete information and is not a tool for removing sensitive data.
Because it can suppress unchanged facts that resemble changed ones, applications that depend on stable facts should first test it on their own data.

\section*{AI Use Statement}
We used an LLM-based coding assistant throughout this project: to implement and run experiments, to analyze
results, and to draft
and revise text and figures. The authors directed the work, approved the experiments and take full responsibility for the content. Every number in the paper
is checked automatically against the experiment log, which records all runs, including failed ones.

\onecolumn\begin{multicols}{2}
\bibliography{refs}
\bibliographystyle{icml2027}
\end{multicols}

\appendix\crefalias{section}{appendix}\crefname{appendix}{Appendix}{Appendices}
\renewcommand{\bottomfraction}{.6}\makeatletter\setlength{\@fptop}{0pt}\setlength{\@fpbot}{0pt plus 1fil}\makeatother
\section{Terms used in this paper}\label{app:terms}
{\small\renewcommand{\arraystretch}{1.06}\begin{longtable}{@{}l >{\raggedright\arraybackslash}p{.71\textwidth}@{}}
\caption{\textbf{Glossary.} The example is a text that says ``Alice works at Acme'' and later ``Alice works at Globex''.}\label{tab:terms}\\
\toprule
Term & Meaning \\
\midrule\endfirsthead\toprule Term & Meaning \\ \midrule\endhead\bottomrule\endfoot
\multicolumn{2}{@{}l}{\grp{Text and task}}\\
Context & the text that the model reads before the question \\
Cue & text that occurs more than once and can bring back what followed it: ``Alice works at'', or a key in a list \\
Key, value & the two parts of an entry such as ``fruit: apple''; also used for facts, where the value is the part that can change (Acme, Globex) \\
Stale value, latest value & a value that has been replaced (Acme); the value that holds at the end (Globex) \\
Stream & one PI-LLM text: a list of entries in which every key gets many values in turn \\
Changed, unchanged, re-mentioned & facts that get a new value; facts stated once; facts stated again with the same value \\
Proactive interference & old memories disturb the recall of newer ones \\
\addlinespace[2pt]
\multicolumn{2}{@{}l}{\grp{Model and method}}\\
Base model & the same published model without \rii{} \\
Attention head, logit & a unit that looks back at earlier tokens; the score that it gives to a token before the softmax \\
Retrieval heads & the 16 heads that react most strongly to repeated text; also called induction heads \\
Surprisal, nat & how unexpected a token is; 3 nats mean a probability of 5\% \\
Gate & the rule that decides which looks of the retrieval heads are recorded \\
Trace & for each token, the total of the recorded attention that it has received so far \\
Marked token & a token whose logit is lowered by at least 1 nat, that is, $\beta$ times its trace is at least 1 \\
Attention sinks, sink rule & the first tokens of a prompt, which attract unused attention; the rule that inhibits them together with other tokens \\
Oracle & a version that is told what a real method cannot know, such as which values are stale; used for analysis only \\
Check before use & a test without labels that finds models in which the trace would also cover current values \\
Cache & the stored internal state of a context that has been read, from which many questions can be answered \\
\addlinespace[2pt]
\multicolumn{2}{@{}l}{\grp{Evaluation}}\\
Development data, test data & data used to design the method; data used only to evaluate it \\
Gain & accuracy with \rii{} minus accuracy of the base model on the same questions \\
95\% confidence interval & range of the gain when whole contexts or streams are redrawn at random; if it excludes zero, we call the gain significant \\
Break-even & the share of updates, or of questions, at which gains and losses cancel \\
Balanced accuracy & mean of the accuracies on the two possible outcomes, so that both count equally \\
Area under the ROC curve & probability that a score ranks a random positive case above a random negative one; 0.5 is chance \\
\end{longtable}}
\FloatBarrier

\section{Experimental details}\label{app:details}
\textbf{Settings of \rii{}.} \Cref{tab:settings} lists every setting. All were fixed on development data before any test, and are the same for
every model and task, except the sink rule, which is off for Llama models. The strength $\beta$ is the only one that sets how strongly \rii{} acts.
\begin{table}[!htb]
\caption{\textbf{Settings of \rii{}.}}\label{tab:settings}
\centering\small\renewcommand{\arraystretch}{1.08}
\begin{tabularx}{\textwidth}{@{}l l X@{}}
\toprule
Setting & Value & Role \\
\midrule
Strength $\beta$ & 80 & scale of the inhibition, \cref{eq:inhibit} \\
Cue threshold $\theta$ & 3 nats & least summed surprisal of a matched cue, \cref{eq:gate} \\
Window $D$ & 4 tokens & how far after an earlier occurrence of the cue a position may lie \\
Longest matched cue & 8 tokens & length up to which the surprisal of a match is summed \\
Heads $K$ & 16 & retrieval heads with the highest score; they record the trace and are inhibited \\
Sink rule & first 4 positions & they pass the gate exactly when another position does; off for Llama models \\
Frozen trace & on & the question and the answer add no trace \\
\bottomrule
\end{tabularx}
\end{table}

\textbf{PI-LLM.} Each stream lists ``key: value'' pairs for 46 keys in random interleaved order and ends with a request for the current
value of every key. With 24 updates per key, a stream has about 6{,}000 to 7{,}100 tokens. An answer counts as correct only if it equals
the latest value. Each experiment uses streams that were never used in development. The scorer reads the requested sentence only. Llama-3.1-8B and Gemma-3-12B
sometimes write ``key: value'' lists instead, and these keys then count as wrong, with and without \rii{}. If such lists are also accepted (an analysis added after the results), the gains of these two models
become $0.098$ \ci{0.025}{0.171} and $0.485$ \ci{0.261}{0.702}; the accuracies of the other twelve do not change.

\textbf{FC-Fresh and FC-Para.} Contexts are numbered lists of facts in which some facts are later replaced by versions with another, made-up value;
the fact with the larger number is valid. Updates were generated for this paper, so no model has seen them. FC-Para replaces the
wording of each update with a fixed paraphrase of its relation that shares no content word with the original. Questions are identical in
both versions.

\textbf{Other benchmarks.} MemoryAgentBench, BABILong and LongMemEval use their official prompts and metrics. In StateBench, the model's answer is the one of the five options to which it gives the highest probability. We use 24 held-out examples per text format and length, up to 16{,}000 tokens. It improves by $0.033$
\ci{0.023}{0.044} when variables are reassigned and is unchanged for constant variables ($-0.002$ \ci{-0.004}{0.000}). Variables
that are incremented rather than reassigned are not helped ($-0.013$ \ci{-0.035}{0.009}), since their latest value depends on the earlier ones. OAKS-Novel covers 15 public-domain
novels with up to 30k tokens in the five-model comparison. On MemoryAgentBench, \rii{} is ahead of chain-of-thought prompting
(the instruction to reason step by step) by $0.128$ \ci{0.018}{0.229}. This margin is no longer significant when we correct for the large number of tests that we made \citep{holm1979simple}.

\textbf{Baselines.} H2O keeps, for each head, the tokens with the most accumulated attention plus the most recent ones, with a budget of 20, 50 or 80\% of the context. DoLa
takes the earlier layer from the lower or from the upper part of the model. Both were tuned per model on development data: the chosen budgets are 50\% (Qwen2.5-7B),
20\% (Mistral-7B) and 80\% (Llama-3.1-8B), and the chosen layer ranges high, high and low. The sliding window keeps the last 4096 tokens
and the first four. The recency bias subtracts 0.5 per 1000 tokens of distance from every attention logit. The control with random positions
adds the same amount of trace at the same moments as \rii{} and treats the sinks in the same way, but it gives the trace to randomly chosen positions.

\textbf{Development.} We explored about 97 configurations on development data before fixing the method. The repository lists
all of them, with the scripts that build our test data, the analysis scripts and a correction for multiple comparisons over all planned tests.

\textbf{Protocol of the check before use.} The check compares how predictable the same text is in two places. A \emph{chat template} is the fixed format, with special tokens, in which a chat model receives a dialogue. (1)~Put the text into the user's turn of this template, with no further instruction, and
compute the surprisal of each token of the text. (2)~Put the same tokens into the model's own turn: the template with an empty user message and an opened assistant turn, followed by the text. (3)~For each text, average the surprisal over all its tokens
in both places and subtract (2) from (1). (4)~Average this difference over the texts. The model fails if the result exceeds $0.5$ nats per token. The question and all template tokens are left out, and nothing is generated.
We use 22 development texts: one FC-Fresh context, one PI-LLM stream and the paragraphs of 20 HotpotQA questions. Fewer are often enough: with 5 random HotpotQA texts, the decision is the same in every one of 5{,}000 draws for 13 models, and in 85\% of the draws for gpt-oss-20b.

\textbf{Numerical setup.} The reference code computes attention in 32-bit precision for the base model and \rii{} alike; \cref{app:fast} says which results use the faster sparse code. For the two 4-bit models, this
base reproduces 64 of 64 greedy tokens of the standard implementation.

\textbf{Queries in \cref{fig:teaser}b.} The figure uses 128 queries. In 8 of them, the latest value starts with the same token as a stale one, so the next token does not tell which value is meant. The bars leave these out ($n=120$).

\textbf{Human data in \cref{fig:teaser}a.} Recall is from Experiment 1 of \citet{anderson1994remembering}: 73.6\% for practiced items, 37.5\% for
their competitors, and 48.4\% for items of unpracticed categories. The surface is the right hemisphere of fsaverage5, a widely used average of human brains. The prefrontal region is centered on the peak reported by \citet{wimber2015retrieval}, at the standard brain coordinates (48, 11, 31) in MNI space. The
visual region follows their anatomical definition (inferior occipital, fusiform, lingual and parahippocampal gyri), drawn with the
Desikan--Killiany atlas.
\FloatBarrier

\section{The latest value under an imperfect trace}\label{app:margin}
\begin{figure}[!htb]
\centering\includegraphics[width=\textwidth]{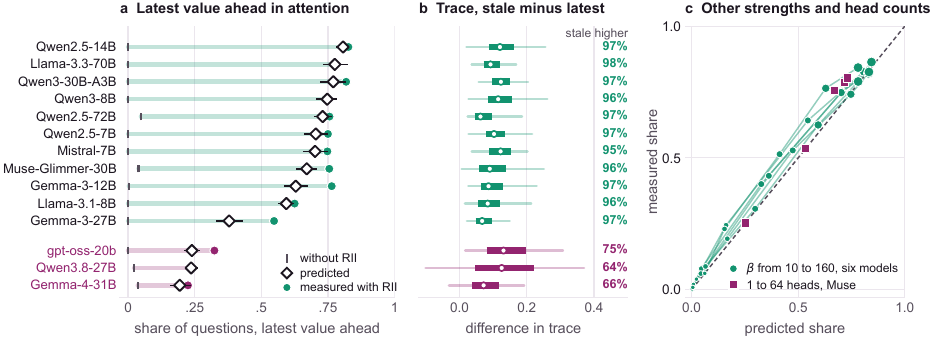}
\caption{\textbf{The attention without \rii{} predicts what \rii{} does.} Models in purple fail the check before use. (a) Share of questions in which the 16 heads attend more to the latest value than to all stale values together. Bars: without \rii{}. Dots: measured with \rii{}. Diamonds: predicted by \cref{prop:margin}, with 95\% intervals over streams.
(b) Trace on the median stale value minus trace on the latest value: median, middle half and middle 90\% of the questions. Right: how many stale values carry more trace than the latest value. (c) The same prediction for five strengths $\beta$ in six models (larger dots, larger $\beta$) and for 1, 4, 8, 16 and 64 heads in Muse-Glimmer-30B.}\label{fig:margin}
\end{figure}
\Cref{prop:exempt} needs assumption (A). Without it, the latest value can receive some trace. What \rii{} does to the balance between the latest and the stale
values then follows exactly from the trace. Fix an inhibited head $h$ and a query position $t$, let $\ell$ and $A=\mathrm{softmax}(\ell)$ be its logits and attention
without \rii{}, and $A'=\mathrm{softmax}(\ell-\beta I[t,\cdot])$ with it. For a set of tokens $J$, let $A(J)=\sum_{j\in J}A[t,j]$, and let
$\langle e^{-\beta I}\rangle_J=\sum_{j\in J}A[t,j]\,e^{-\beta I[t,j]}/A(J)$ be the attention-weighted average.
\begin{proposition}[Margin]\label{prop:margin}
Let $J_k$ be the tokens of the latest value and $J_s$ those of the stale values. Then
\begin{equation*}\log\frac{A'(J_k)}{A'(J_s)}\;=\;\log\frac{A(J_k)}{A(J_s)}+\delta,\qquad \delta=\log\frac{\langle e^{-\beta I}\rangle_{J_k}}{\langle e^{-\beta I}\rangle_{J_s}}.\end{equation*}
If $I[t,j]\le\epsilon$ for all $j\in J_k$ and $I[t,j']\ge\gamma$ for all $j'\in J_s$, then $\delta\ge\beta(\gamma-\epsilon)$.
\end{proposition}
\begin{proof}
The normalizer of the softmax cancels in any ratio, so
\begin{equation*}\frac{A'(J_k)}{A'(J_s)}=\frac{\sum_{j\in J_k}A[t,j]\,e^{-\beta I[t,j]}}{\sum_{j'\in J_s}A[t,j']\,e^{-\beta I[t,j']}}=\frac{A(J_k)\,\langle e^{-\beta I}\rangle_{J_k}}{A(J_s)\,\langle e^{-\beta I}\rangle_{J_s}},\end{equation*}
which is the first claim. For the second, $\langle e^{-\beta I}\rangle_{J_k}\ge e^{-\beta\epsilon}$ and $\langle e^{-\beta I}\rangle_{J_s}\le e^{-\beta\gamma}$.
\end{proof}
\Cref{prop:exempt} is the case $\epsilon=0$, where $\delta\ge\beta\gamma$. The bound says little when one of the stale values has little trace, as the value just before the latest does; the equation itself is
exact. Both hold for fixed logits: earlier layers, other heads and later layers can still change the answer.
The proposition explains the check of \cref{sec:mech}. We call a value \emph{marked} if \rii{} lowers its logit by at least 1 nat, that is, if $\beta$ times its trace is at least 1. In the eleven models that pass the check, at most 11\% of current PI-LLM values are marked and at least 96\% of
the outdated ones, so the latest value usually has the smaller trace. In the three models that fail, 87\% to 100\% of the current values are marked. A marked latest value can still
carry less trace than the stale ones, but a large shift $\delta$ is no longer assured.

\textbf{From one head to sixteen.} The proposition holds for a single head, and each head has its own normalizer. We therefore compute $A'$ for every head separately, normalized over the whole context, add the predicted attention of the 16 heads, and only then
take the ratio $o'$. Applying the formula to the mean attention would be a further approximation, which we do not make. The measured ratio is formed in the same way.

\textbf{The prediction holds.} For 14 models we compute $\log o'$ from two quantities of the model \emph{without} \rii{}, its attention and its trace, and compare its sign with the measured one (\cref{fig:margin}). We use eight new PI-LLM streams
and 345 to 356 questions per model. They agree for 91\% \ci{90}{92} of the questions, and for 83\% to 97\% in each model. The prediction also follows \rii{} when $\beta$ or the number of heads changes. Most errors (78\%)
are too cautious: the latest value leads although the rule says no, above all in the Gemma-3 models. This is where fixed logits are a poor approximation.

\textbf{Simpler rules do worse.} In most models the latest value leads in most questions, so a high accuracy alone says little. \Cref{tab:margin} compares the prediction, which has no fitted parameter, with simpler rules. The most frequent outcome of each model
is right for 74\% of the questions, and the attention without \rii{} for 37\%. A cut-off fitted on the other seven streams reaches 76\% on this attention and 78\% on the trace alone. The prediction is better than each of them in every model, by $0.134$ \ci{0.122}{0.146} over the best on average.
In balanced accuracy, the mean of the accuracies on both outcomes, it has $0.904$ against at most $0.642$. Its area under the ROC curve, the probability that it ranks a random question in which the latest value leads above a random one in which it does not, is $0.98$, against $0.66$ for the attention and $0.78$ for the trace. \rii{} changes the order in 3{,}109 of the 4{,}942 questions. The prediction is right for 87\% of these and for 94\% of the others. The median
error of the predicted $\log o'$ is $0.35$ nats; the attention without \rii{} is off by $3.97$. We added these comparisons after seeing the main result.
\begin{table}[!htb]
\caption{\textbf{The prediction beats simpler rules in every model.} Accuracy in predicting whether the latest value gets more attention than all stale values under \rii{}. Majority: most frequent outcome of the model. Attention: order without \rii{}. Trace: the same formula with
equal attention on all values. Fitted: with the best cut-off on the other seven streams. Right: number of questions by prediction and measurement (L: latest value leads, S: stale values lead). $^\dagger$Fails the check before use.}\label{tab:margin}
\centering\small\setlength{\tabcolsep}{4pt}
\begin{tabular}{@{}l cccccc cc cccc@{}}
\toprule
& \multicolumn{6}{c}{\textbf{Accuracy}} & \multicolumn{2}{c}{\textbf{Balanced accuracy}} & \multicolumn{4}{c@{}}{\textbf{Predicted\,/\,measured}} \\
\cmidrule(lr){2-7}\cmidrule(lr){8-9}\cmidrule(l){10-13}
Model & Majority & Attention & Trace & \shortstack{Attention,\\fitted} & \shortstack{Trace,\\fitted} & \shortstack{Predic-\\tion} & \shortstack{Trace,\\fitted} & \shortstack{Predic-\\tion} & L/L & S/L & L/S & S/S \\
\midrule
Qwen2.5-7B & .750 & .250 & .307 & .756 & .807 & \textbf{.886} & .659 & \textbf{.879} & 236 & 28 & 12 & 76 \\
Qwen2.5-14B & .827 & .173 & .233 & .841 & .832 & \textbf{.969} & .588 & \textbf{.968} & 282 & 9 & 2 & 59 \\
Qwen2.5-72B & .756 & .293 & .278 & .801 & .767 & \textbf{.940} & .563 & \textbf{.937} & 251 & 15 & 6 & 80 \\
Qwen3-8B & .741 & .259 & .366 & .730 & .824 & \textbf{.920} & .749 & \textbf{.893} & 248 & 13 & 15 & 76 \\
Qwen3-30B-A3B & .818 & .182 & .543 & .821 & .841 & \textbf{.946} & .623 & \textbf{.961} & 270 & 18 & 1 & 63 \\
Mistral-7B & .748 & .252 & .406 & .733 & .730 & \textbf{.890} & .546 & \textbf{.884} & 231 & 27 & 11 & 76 \\
Llama-3.1-8B & .625 & .375 & .480 & .631 & .696 & \textbf{.884} & .657 & \textbf{.884} & 194 & 26 & 15 & 117 \\
Llama-3.3-70B & .773 & .227 & .491 & .761 & .830 & \textbf{.963} & .660 & \textbf{.945} & 266 & 6 & 7 & 73 \\
Gemma-3-12B & .764 & .239 & .298 & .781 & .758 & \textbf{.848} & .533 & \textbf{.888} & 221 & 51 & 3 & 81 \\
Gemma-3-27B & .548 & .452 & .478 & .683 & .610 & \textbf{.826} & .621 & \textbf{.840} & 134 & 61 & 1 & 160 \\
Muse-Glimmer-30B & .755 & .285 & .270 & .811 & .732 & \textbf{.887} & .528 & \textbf{.906} & 233 & 35 & 5 & 82 \\
gpt-oss-20b$^\dagger$ & .676 & .676 & .685 & .761 & .727 & \textbf{.865} & .648 & \textbf{.812} & 76 & 39 & 9 & 231 \\
Qwen3.8-27B$^\dagger$ & .763 & .769 & .834 & .758 & .856 & \textbf{.961} & .816 & \textbf{.945} & 77 & 7 & 7 & 264 \\
Gemma-4-31B$^\dagger$ & .775 & .750 & .795 & .775 & .857 & \textbf{.952} & .797 & \textbf{.907} & 66 & 14 & 3 & 273 \\
\midrule
Mean / total & .737 & .370 & .462 & .760 & .776 & \textbf{.910} & .642 & \textbf{.904} & 2{,}785 & 349 & 97 & 1{,}711 \\
 
\bottomrule
\end{tabular}
\end{table}

\textbf{It explains where \rii{} fails.} The three models that fail the check have the three lowest predicted shares of all fourteen. In the eleven others, 95\% to 98\% of the stale values carry more trace than the latest value; in these three only 64\% to 75\% do, so
$\delta$ is small. Over all models, a larger predicted increase in the share of questions in which the latest value leads goes with a larger gain on PI-LLM (rank correlation $\rho=0.62$, $p$-value 0.019). This comes from the contrast between the two groups: among the eleven models alone, $\rho$ is only $0.22$. For
Mistral and Llama the predicted order is high but the gain is small, since other heads carry the stale value too. 

\textbf{What it does not explain.} The rule is about attention, not about answers. The latest value leads in the 16 heads for 88\% of the 795 errors that \rii{} corrects and for 57\% of the 3{,}358 that remain. Favoring the latest value in these heads thus goes with a correction, but it neither
guarantees one nor is strictly required.
Within a model, the prediction also separates the errors that \rii{} corrects from those it does not (area under the ROC curve 0.72 \ci{0.69}{0.74}), but the head start $-\log o$ of the stale values alone does so slightly better, by $0.059$. The rule should therefore not be read as a predictor of the gain in accuracy.
\FloatBarrier

\section{Updates mixed with added facts}\label{app:mix}
\begin{figure}[!htb]
\vspace{4pt}\centering
\includegraphics[width=.94\textwidth]{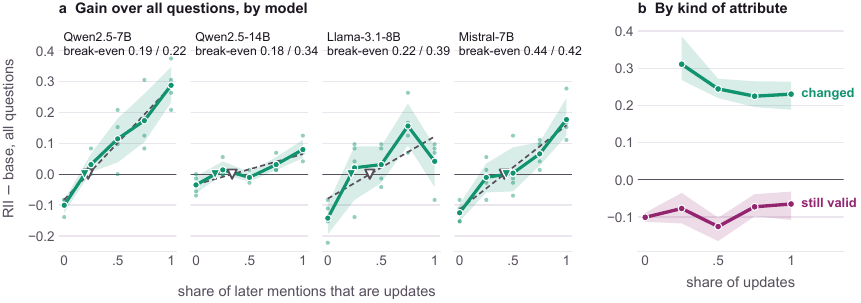}
\caption{\textbf{Where \rii{} breaks even differs between models.} FC-Mix, 1{,}440 questions per model. (a) Gain over all questions; dots are single contexts, bands 95\% intervals. Filled triangle and first number:
break-even of the curve through the level means. Open triangle and second number: break-even of the fitted line (dashed). (b) Mean gain of the four models on attributes that changed and on attributes that are still valid.}\label{fig:mix}
\end{figure}
\textbf{FC-Mix.} Each context introduces 24 people with three attributes (city, employer, language) and then names every person exactly
three more times. A later mention is either an update of one attribute, in the same wording with a new value, or a fact of a fourth kind
(a sport, an instrument or a pet). In a context with update share $p$, exactly $72p$ of the 72 later mentions are updates. Each level
$p\in\{0, 0.25, 0.5, 0.75, 1\}$ has four test contexts, and every question asks for the current value of one of the three attributes
(1{,}440 questions). The break-even share $p^\ast$ is where the gain crosses zero. Our planned estimate fits a straight line to the gains of the single contexts; its interval resamples contexts
within each level. The analysis and all predictions were fixed before we ran the models. \Cref{fig:mix} shows the result. The gain is higher at $p=1$ than at $p=0$ in every model, and at $p=1$ it is significant in three of the four; for Llama-3.1-8B it is $0.042$ \ci{-0.042}{0.090}.

\textbf{The break-even share depends on the assumed curve.} For the mean of the four models, the line gives $0.33$ \ci{0.28}{0.38} and explains $0.82$ of the variance over contexts. Connecting
the level means instead gives $0.22$ \ci{0.17}{0.36}, and so does the best curve that never falls. For Llama-3.1-8B a line does not describe the data well (test of lack of fit, $p$-value 0.030); for the other three models and the mean it is not
rejected ($p$-value at least $0.10$). We added this comparison after seeing the data. The share is an estimate for this test, not a constant of \rii{}: it will change with the number of repetitions, the similarity of the facts and the model.

\textbf{By kind of attribute.} Changed attributes gain at every level, and attributes that stay valid lose $0.07$ to $0.13$ on average, even at $p=1$.
These attributes collect trace although they are still true: an update of one attribute names the person again, which can bring back the person's other attributes, and an update of the same attribute for another person can bring them back too.

\textbf{How much could a more selective trace gain?} \rii{} does not know which facts are outdated or what a question asks. To see what this costs, we compare it with versions that do know (\cref{tab:select}). They filter the same trace and act only while the model answers.
The study uses two small models outside our set of fourteen, and we fixed the predictions before the test contexts ran. If only the trace on outdated facts is kept, 36\% of the total trace remains. This oracle keeps the gain on changed attributes ($0.220$ \ci{0.194}{0.245} over the base model) and removes the loss on valid ones
($0.051$ \ci{0.031}{0.071} above the base model). Here, the trace on outdated facts thus carries the gain, and the rest of the trace carries the loss. Keeping only facts of the asked attribute, which does not require knowing what is outdated, but does require knowing where each fact begins and ends, gives back 55\% of what the oracle gives back on valid attributes (we had predicted less than half) and
loses $0.045$ \ci{0.028}{0.063} on changed ones. Keeping only the trace that was added while the model read facts about the asked person removes the loss in Qwen3-1.7B but not in Qwen2.5-1.5B. None of these versions is a method that could be used as it is, and larger models may differ. They suggest that valid facts could be protected by a better choice of what to inhibit.
\begin{table}[!htb]
\caption{\textbf{The trace on outdated facts carries the gain, the rest of the trace the loss.} FC-Mix, 1{,}440 questions per model, accuracy on attributes that changed and on attributes that are still valid. Indented rows filter the trace with knowledge that \rii{} does not have, and act only while the model answers.}\label{tab:select}
\centering\small\setlength{\tabcolsep}{5pt}
\begin{tabular}{@{}l cc cc cc@{}}
\toprule
& \multicolumn{2}{c}{\textbf{Qwen2.5-1.5B}} & \multicolumn{2}{c}{\textbf{Qwen3-1.7B}} & \multicolumn{2}{c@{}}{\textbf{Mean}} \\
\cmidrule(lr){2-3}\cmidrule(lr){4-5}\cmidrule(l){6-7}
Trace used & Changed & Valid & Changed & Valid & Changed & Valid \\
\midrule
Base & .126 & .467 & .445 & .863 & .285 & .665 \\
\rii{} & .325 & .193 & .653 & .791 & .489 & .492 \\
\rii{}, only while answering & .351 & .240 & .654 & .805 & .503 & .522 \\
\quad outdated facts only (oracle) & .328 & .536 & .682 & .896 & .505 & .716 \\
\quad facts of the asked attribute only & .304 & .439 & .611 & .819 & .457 & .629 \\
\quad trace added at facts about the asked person only & .225 & .203 & .644 & .869 & .435 & .536 \\
 
\bottomrule
\end{tabular}
\end{table}
\FloatBarrier

\section{Chats in which some facts change and others last}\label{app:chat}
\textbf{Task.} MemConflict \citep{tao2026memconflict} simulates long relationships between a user and an assistant. We use its 30 users, each with the first half of the sessions and with all of them, and keep the first four exchanges of every
session (15{,}000 to 17{,}000 tokens on average). There are 306 questions about values that changed (city, company, job title, industry, marital status, partner) and 250 about preferences that hold in one named situation and never change. We
fixed the questions, the score and the analysis before any model saw the data. As a baseline, the model first writes a profile of the user (at most 1{,}500 tokens) and answers from it alone.
\begin{table}[!htb]
\caption{\textbf{In chats, \rii{} gains on changed facts and loses on similar facts that last.} Difference: \rii{} minus base, with 95\% intervals (users resampled). Time: seconds that each method adds per context before the first question.
$^\ast$Without the sink rule. $^b$Measured with the slower reference code (\cref{app:fast}) on two GPUs; its times do not compare with the others.}\label{tab:chat}
\centering\small\setlength{\tabcolsep}{3pt}
\begin{tabular}{@{}l cccc cccc cc@{}}
\toprule
& \multicolumn{4}{c}{\textbf{Changed facts}} & \multicolumn{4}{c}{\textbf{Preferences that last}} & \multicolumn{2}{c@{}}{\textbf{Added time (s)}} \\
\cmidrule(lr){2-5}\cmidrule(lr){6-9}\cmidrule(l){10-11}
Model & Base & \rii{} & Profile & difference & Base & \rii{} & Profile & difference & \rii{} & Profile \\
\midrule
Qwen2.5-7B & .725 & .765 & .742 & \up{+.039} \ci{.007}{.071} & .620 & .564 & .156 & \down{-.056} \ci{-.086}{-.030} & 4.3 & 17 \\
Qwen2.5-14B & .791 & .820 & .797 & \up{+.029} \ci{.006}{.056} & .812 & .692 & .232 & \down{-.120} \ci{-.162}{-.073} & 7.3 & 32 \\
Qwen3-8B & .650 & .660 & .778 & \nsig{+.010} \ci{-.010}{.029} & .532 & .476 & .108 & \down{-.056} \ci{-.099}{-.012} & 5.0 & 31 \\
Mistral-7B & .712 & .791 & .673 & \up{+.078} \ci{.029}{.129} & .464 & .352 & .104 & \down{-.112} \ci{-.159}{-.072} & 5.2 & 26 \\
Llama-3.1-8B$^\ast$ & .729 & .765 & .725 & \up{+.036} \ci{.009}{.064} & .828 & .772 & .204 & \down{-.056} \ci{-.082}{-.029} & 4.5 & 42 \\
Gemma-3-12B$^b$ & .657 & .696 & .810 & \nsig{+.039} \ci{-.003}{.078} & .684 & .636 & .260 & \nsig{-.048} \ci{-.105}{.003} & 27.7 & 351 \\
\midrule
Mean & .711 & .749 & .754 & \up{+.039} \ci{.022}{.055} & .657 & .582 & .177 & \down{-.075} \ci{-.093}{-.055} & & \\
 
\bottomrule
\end{tabular}
\end{table}

\textbf{Result.} \Cref{tab:chat} shows a trade. \rii{} improves changed facts in every model, significantly in four, by $0.039$ on average. It lowers accuracy on lasting preferences in every model, by $0.075$ on average, and by more
with all sessions ($0.084$) than with the first half ($0.053$). A chat names the same topics again and again, so preferences that are still true probably also collect trace, as in FC-Mix. Part of the loss is a matter of wording, such as ``cold brew'' for ``Cold Brew
Coffee''. If answers count whose words are a subset or superset of the correct ones, a rule we added after seeing the results, the loss is $0.065$ and the gain $0.040$.

\textbf{When would it pay off?} With these two effects, \rii{} breaks even if 66\% \ci{53}{79} of the questions are about changed facts; here they are 55\%. This is a share of questions, while the break-even of FC-Mix is a share of later mentions, so the two numbers do not compare.

\textbf{Writing a profile first.} One alternative is to let the model first write a profile of the user and answer from it. The profile does as well as \rii{} on changed facts (difference $-0.005$ \ci{-0.045}{0.034}), but it leaves out most preferences and scores $0.479$ below the base model on them. Of the 360 profiles, 141 reached the length limit,
including all 60 of Gemma-3-12B. The limit does not explain the loss: on the 219 profiles that ended by themselves, the profile again equals \rii{} on changed facts ($0.768$ each) and scores $0.161$ on preferences, against $0.656$ for the base model and $0.583$ for \rii{}.
We tested one instruction and one length limit; other ways to keep a profile may do better.
\FloatBarrier

\section{Other ways to forget}\label{app:rewrite}
\begin{figure}[!htb]
\centering\includegraphics[width=\textwidth]{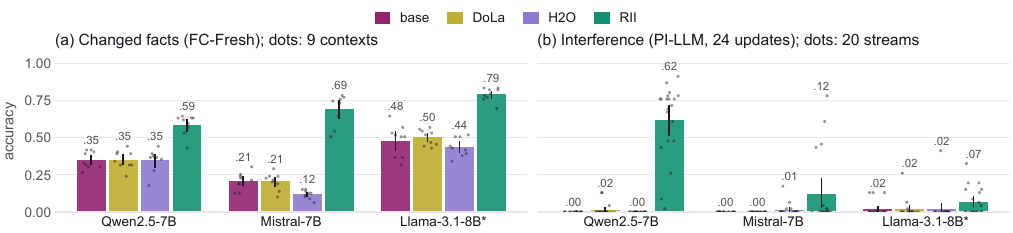}
\caption{\textbf{Published training-free methods do not remove interference.} Each baseline uses its best setting per model on
development data. Bars: means. Whiskers: 95\% confidence intervals. Dots: single contexts (a) or streams (b). $^\ast$Without the sink
rule.}\label{fig:base}
\end{figure}

\textbf{Published methods.} \Cref{fig:base} compares \rii{} with H2O and DoLa in three models, each at its best setting per model.

\textbf{Rewriting the context.} The same model first gets the whole context with the instruction to keep only the newest fact when several disagree, to keep all other facts, and to output one fact per line (at most 10{,}000 tokens). It then answers from its own text alone. Contexts and questions are those
of FC-Fresh; we test the five models whose cost we can compare in the same code. \Cref{tab:rewrite} shows the result.
\begin{table}[!htb]
\caption{\textbf{Rewriting the context costs minutes and does not remove outdated facts.} FC-Fresh, 711 changed and 189 unchanged facts. Clean: share of changed facts for which the rewritten text keeps the latest value and no earlier one. Time: seconds that each method adds per context before the first question. Base and \rii{} differ from \cref{tab:main} by at most 0.009, since all three columns use the sparse code of \cref{app:fast}.}\label{tab:rewrite}
\centering\small\setlength{\tabcolsep}{5pt}
\begin{tabular}{@{}lccccccccc@{}}
\toprule
& \multicolumn{3}{c}{Changed facts} & \multicolumn{3}{c}{Unchanged facts} & & \multicolumn{2}{c}{Added time (s)}\\
\cmidrule(lr){2-4}\cmidrule(lr){5-7}\cmidrule(l){9-10}
Model & Base & \rii{} & Rewrite & Base & \rii{} & Rewrite & Clean & \rii{} & Rewrite\\
\midrule
Qwen2.5-7B & 0.347 & \textbf{0.596} & 0.108 & 1.000 & 0.984 & 0.847 & 0.02 & 1.7 & 236\\
Qwen2.5-14B & 0.648 & \textbf{0.790} & 0.547 & 1.000 & 0.984 & 0.878 & 0.24 & 3.0 & 469\\
Qwen3-8B & 0.108 & \textbf{0.278} & 0.111 & 0.995 & 0.989 & 0.995 & 0.00 & 2.0 & 318\\
Mistral-7B & 0.214 & \textbf{0.688} & 0.143 & 0.989 & 0.974 & 0.979 & 0.01 & 2.0 & 321\\
Llama-3.1-8B & 0.484 & \textbf{0.790} & 0.428 & 0.979 & 0.968 & 0.984 & 0.02 & 1.7 & 223\\
\bottomrule
\end{tabular}
\end{table}

\textbf{Why rewriting fails.} The models mostly copy. Between 78\% and 100\% of the lines they write are lines of the input, and the text is about as long as the input. Of the 45 texts, 11 reached the length limit; without these, \rii{} still leads in every model, by $0.147$ to $0.547$.
When Qwen2.5-14B does leave only the latest value, its answer is right in 97\% of the cases. A clean state would thus solve the task, but models of this size do not produce one from a single instruction. A larger writer or several passes could do better, at a higher cost.

\textbf{Parsing.} When the format is known, no model is needed: on PI-LLM, a script that takes the last value after each key is always right. \rii{} is meant for text whose format is not known in advance.
\FloatBarrier

\section{Which value the model reports}\label{app:answers}
\begin{figure}[!htb]
\centering
\includegraphics[width=.48\textwidth]{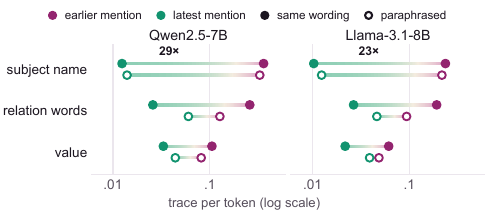}
\caption{\textbf{Inhibition concentrates on the earlier mention of the entity.} Mean trace per token on each part of a revised fact, at
its earlier and at its latest mention (logarithmic scale). Filled: the update repeats the wording. Open: the update is
paraphrased.}\label{fig:names}
\end{figure}

\textbf{Names carry the update.} In revised facts, the earlier mention of an entity's name receives 18 to 29 times more trace per token
than its latest mention (\cref{fig:names}). Each new mention of a name retrieves, and so inhibits, the earlier one. Attention for that
entity then settles on its latest mention, and with it on the current fact. Paraphrasing the relation leaves the names intact, which
is why the gain survives it. Consistent with this account, the gain is larger for names of several tokens than for
single-token names, by $0.094$ \ci{0.049}{0.139}.

\begin{figure}[!htb]
\centering\includegraphics[width=\textwidth]{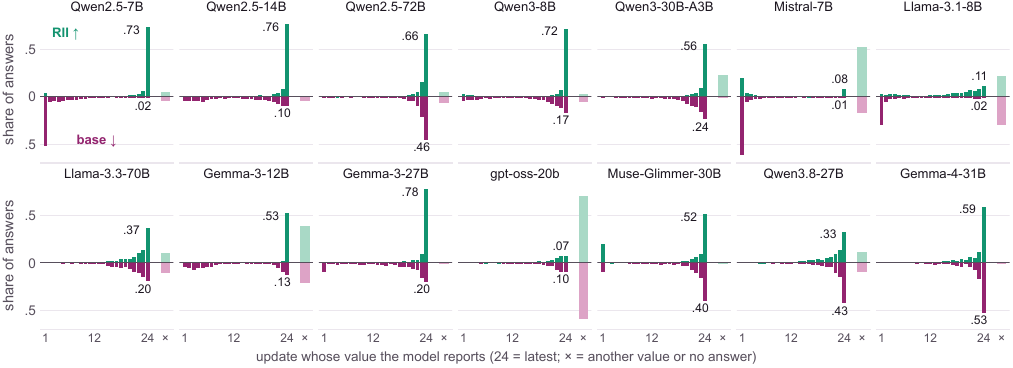}
\caption{\textbf{\rii{} moves answers from outdated values to the latest one.} Share of all PI-LLM answers that report the value of each
of the 24 updates, with \rii{} (green, upward) and without (purple, downward). Numbers give the share of the latest value, which is the
accuracy in \cref{tab:main}. Pale bars: the answer is no value of the key, or the key is missing. With \rii{}, Qwen3-30B-A3B reports a
value of another key in 23\% of its answers, Mistral-7B leaves more keys unanswered, and Muse-Glimmer-30B reports the first value more often
(0.10 to 0.20).}\label{fig:answers}
\end{figure}

\Cref{fig:answers} shows, for every model, which of the 24 values of a key its answers report, with and without \rii{}.

\section{Settings and number of heads}\label{app:heads}
\begin{figure}[!htb]
\centering\includegraphics[width=\textwidth]{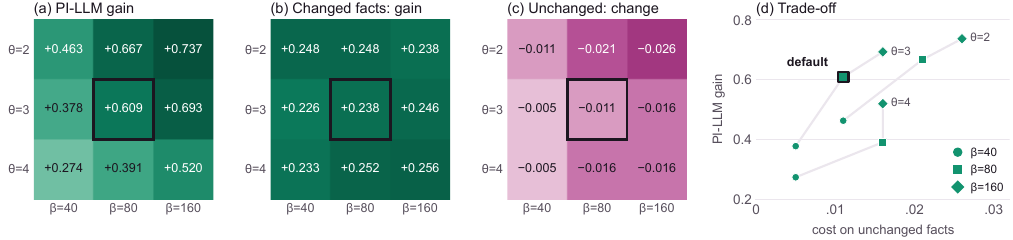}
\caption{\textbf{\rii{} is robust to its settings.} Qwen2.5-7B with different thresholds $\theta$ and strengths
$\beta$; the default is outlined. PI-LLM here uses other streams than \cref{tab:main}, so the gain at the default differs slightly. (a) Gain on PI-LLM. (b) Gain on changed facts. (c) Change on unchanged facts. (d) Gain
against cost.}\label{fig:grid}
\end{figure}

\textbf{Strength and threshold.} \Cref{fig:grid} shows every combination of three strengths and three thresholds. A larger $\beta$ or a smaller
$\theta$ reduces interference further, at a small cost on unchanged facts.

\textbf{Which parts are needed?} \Cref{tab:abl} removes one part of the gate at a time, on the 10 streams and 947 questions of the
counting and recency controls in \cref{tab:controls}. Without any gate, every attention of the 16 heads adds to the trace. Qwen2.5-7B then loses $0.162$ \ci{0.127}{0.195}
of its accuracy on changed facts and $0.074$ on unchanged ones, and Llama-3.1-8B stops producing answers in the requested format. Matching
cues without the surprisal filter costs Qwen2.5-7B $0.093$ \ci{0.065}{0.125} on changed facts; on Llama-3.1-8B it is about as good as
\rii{} on changed facts. It also scores higher there on PI-LLM, but part of this lead comes from the answer format: when plain ``key: value'' lists are also accepted, it is
$0.033$ \ci{-0.091}{0.139}. The sink rule makes no difference for Qwen2.5-7B and breaks the answer format of Llama-3.1-8B,
which is why it is off there. The gate is thus needed in both models; the filter matters in one.

\textbf{When does inhibition act?} \rii{} acts while the model reads the context for the second time and while it answers. On the same questions, inhibiting only while reading does nothing for Qwen2.5-7B ($0.349$ on changed facts, $0.000$ on PI-LLM),
and inhibiting only while answering does as well as both ($0.591$ against $0.588$, and $0.730$ against $0.715$). In Llama-3.1-8B both stages contribute: changed facts rise from $0.481$ to $0.592$ with the first, to $0.650$ with the second, and to $0.792$ with both.

\textbf{Is the sink rule needed?} \Cref{tab:sink} leaves it out in the other eleven models that use it. Eight of them then lose accuracy on at least one task,
most of all Mistral-7B, by $0.219$ on changed facts, and none improves significantly. Unchanged facts are not affected. Most of the gain does not depend on the rule: without
it, \rii{} still improves changed facts in seven of the eleven models. We expected the rule to be dispensable; it is not.
\begin{table}[!htb]
\caption{\textbf{Which parts of \rii{} are needed.} PI-LLM (10 streams, 24 updates) and FC-Fresh accuracy; differences to
\rii{} with 95\% intervals (contexts resampled). For Llama-3.1-8B, \rii{} runs without the sink rule. $^b$None of the 947 FC-Fresh answers contains the correct
value; nearly all repeat a set phrase. The 10 streams are not those of \cref{tab:main}, so the base model has $0.000$ here and $0.017$ there. On PI-LLM, at least 9 of 10 streams are not in the requested format.}\label{tab:abl}
\centering\small\setlength{\tabcolsep}{2.8pt}
\begin{tabular}{@{}l cccc cc@{}}
\toprule
& \textbf{PI-LLM} & \multicolumn{3}{c}{\textbf{FC-Fresh accuracy}} & \multicolumn{2}{c@{}}{\textbf{Difference to \rii{}}} \\
\cmidrule(lr){3-5}\cmidrule(l){6-7}
Variant & accuracy & Changed & Unchanged & Re-mentioned & Changed & Unchanged \\
\midrule
\addlinespace[1pt]\multicolumn{7}{@{}l}{\grp{Qwen2.5-7B}}\\
\quad Base model & .000 & .350 & 1.00 & .979 & \down{-.238} \ci{-.278}{-.194} & \nsig{+.011} \ci{.000}{.032} \\
\rowcolor{jadebg}\quad \rii{} & .715 & .588 & .989 & .830 & \textit{\textcolor{ink2}{reference}} & \textit{\textcolor{ink2}{reference}} \\
\quad \rii{} without the sink rule & .709 & .591 & .989 & .809 & \nsig{+.003} \ci{-.007}{.011} & \nsig{+.000} \ci{.000}{.000} \\
\quad Cue match without the surprisal filter & .674 & .495 & .968 & .787 & \down{-.093} \ci{-.125}{-.065} & \down{-.021} \ci{-.037}{-.005} \\
\quad Attention only (no gate) & .589 & .426 & .915 & .766 & \down{-.162} \ci{-.195}{-.127} & \down{-.074} \ci{-.132}{-.016} \\
\addlinespace[1pt]\multicolumn{7}{@{}l}{\grp{Llama-3.1-8B}}\\
\quad Base model & .033 & .481 & .968 & .957 & \down{-.311} \ci{-.359}{-.266} & \nsig{-.005} \ci{-.016}{.000} \\
\rowcolor{jadebg}\quad \rii{} & .091 & .792 & .974 & .957 & \textit{\textcolor{ink2}{reference}} & \textit{\textcolor{ink2}{reference}} \\
\quad \rii{} with the sink rule$^b$ & .000 & .000 & .000 & .000 & \down{-.792} \ci{-.817}{-.762} & \down{-.974} \ci{-.995}{-.952} \\
\quad Cue match without the surprisal filter & .196 & .786 & .958 & .915 & \nsig{-.006} \ci{-.034}{.023} & \nsig{-.016} \ci{-.037}{.000} \\
\quad Attention only (no gate)$^b$ & .000 & .000 & .000 & .000 & \down{-.792} \ci{-.817}{-.762} & \down{-.974} \ci{-.995}{-.952} \\
 
\bottomrule
\end{tabular}
\end{table}

\begin{table}[!htb]
\caption{\textbf{Outside the Llama family, the sink rule helps.} Accuracy with the full method and without the sink rule, on the streams and questions of \cref{tab:main}; differences with 95\% intervals. $^\dagger$Fails the check before use (\cref{sec:mech}).}\label{tab:sink}
\centering\small\setlength{\tabcolsep}{3pt}
\begin{tabular}{@{}l ccc ccc ccc@{}}
\toprule
& \multicolumn{3}{c}{\textbf{PI-LLM}} & \multicolumn{3}{c}{\textbf{Changed facts}} & \multicolumn{3}{c@{}}{\textbf{Unchanged facts}} \\
\cmidrule(lr){2-4}\cmidrule(lr){5-7}\cmidrule(l){8-10}
Model & \rii{} & no rule & difference & \rii{} & no rule & difference & \rii{} & no rule & difference \\
\midrule
Qwen2.5-14B & .763 & .668 & \down{-.095} \ci{-.168}{-.045} & .783 & .740 & \down{-.044} \ci{-.080}{-.011} & .979 & .995 & \nsig{+.016} \ci{.000}{.032} \\
Qwen2.5-72B & .664 & .585 & \down{-.079} \ci{-.113}{-.048} & .842 & .837 & \nsig{-.006} \ci{-.020}{.007} & .995 & 1.00 & \nsig{+.005} \ci{.000}{.016} \\
Qwen3-8B & .715 & .751 & \nsig{+.036} \ci{-.090}{.147} & .280 & .225 & \down{-.055} \ci{-.079}{-.034} & .989 & .989 & \nsig{+.000} \ci{-.016}{.016} \\
Qwen3-30B-A3B & .561 & .641 & \nsig{+.080} \ci{-.076}{.276} & .198 & .111 & \down{-.087} \ci{-.111}{-.062} & .995 & .989 & \nsig{-.005} \ci{-.021}{.011} \\
Mistral-7B & .085 & .162 & \nsig{+.077} \ci{-.016}{.186} & .692 & .473 & \down{-.219} \ci{-.248}{-.190} & .974 & .974 & \nsig{+.000} \ci{-.021}{.021} \\
Gemma-3-12B & .526 & .422 & \nsig{-.104} \ci{-.433}{.224} & .880 & .872 & \nsig{-.008} \ci{-.018}{.000} & .968 & .968 & \nsig{+.000} \ci{-.016}{.016} \\
Gemma-3-27B & .776 & .715 & \down{-.061} \ci{-.102}{-.028} & .660 & .641 & \down{-.018} \ci{-.030}{-.007} & .995 & 1.00 & \nsig{+.005} \ci{.000}{.016} \\
Muse-Glimmer-30B & .515 & .524 & \nsig{+.009} \ci{-.024}{.039} & .662 & .632 & \down{-.031} \ci{-.053}{-.011} & .989 & .989 & \nsig{+.000} \ci{-.016}{.016} \\
gpt-oss-20b$^\dagger$ & .072 & .033 & \nsig{-.039} \ci{-.130}{.052} & .444 & .423 & \down{-.021} \ci{-.035}{-.008} & .926 & .910 & \nsig{-.016} \ci{-.042}{.011} \\
Qwen3.8-27B$^\dagger$ & .326 & .335 & \nsig{+.009} \ci{-.039}{.054} & .890 & .880 & \nsig{-.010} \ci{-.027}{.006} & .974 & .974 & \nsig{+.000} \ci{.000}{.000} \\
Gemma-4-31B$^\dagger$ & .593 & .615 & \nsig{+.022} \ci{-.013}{.054} & .994 & .992 & \nsig{-.003} \ci{-.007}{.000} & 1.00 & 1.00 & \nsig{+.000} \ci{.000}{.000} \\
 
\bottomrule
\end{tabular}
\end{table}

\begin{figure}[!htb]
\centering\includegraphics[width=.76\textwidth]{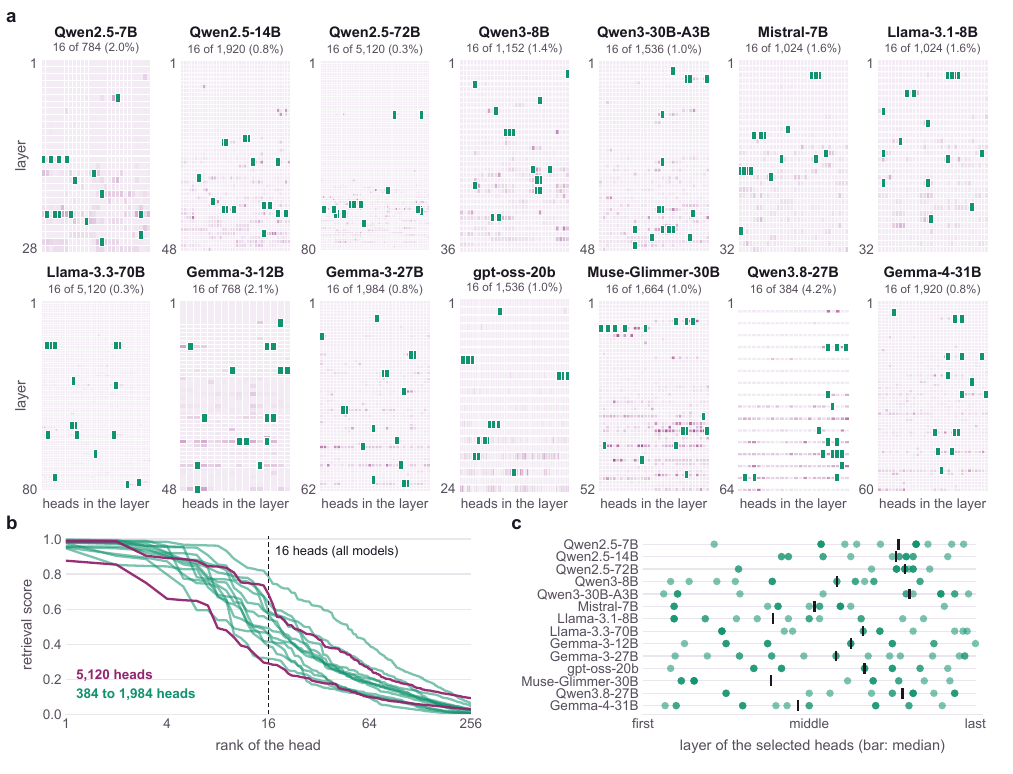}
\caption{\textbf{The 16 heads that \rii{} uses in each model.} (a) Every attention head as one cell. Green: chosen. Other heads are shaded by retrieval
score. (b) Retrieval score by rank; each line is one model. (c) Depth of the chosen heads; each dot is a head. Qwen3.8-27B has attention heads only in every fourth layer; the other rows stay blank.}\label{fig:heads}
\end{figure}

\textbf{Which heads are chosen?} \Cref{fig:heads} marks the 16 heads in every model. They are between 0.3\% and 4.2\% of all heads; the largest share is in Qwen3.8-27B, where only every fourth layer has attention heads.
They are spread over the model: 13 of the 14 models have some in the first third of the layers, and in ten models most of them are in the second half. Many other heads have a lower but clear retrieval score. This may explain why adding heads
strengthens the effect.

\begin{figure}[!htb]
\centering\includegraphics[width=.73\textwidth]{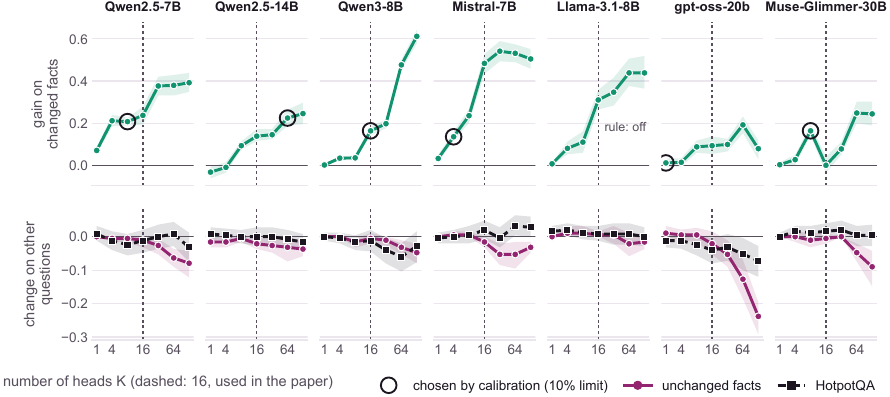}
\caption{\textbf{The gain grows with the number of heads, and so do the side effects.} \rii{} with the $K$ heads of highest retrieval score. Top:
gain on the 711 changed-fact questions of FC-Fresh. Bottom: change on its 189 questions about unchanged facts and on 250 HotpotQA questions. Bands: 95\% confidence
intervals. Rings: the number picked by the calibration rule of this appendix with a 10\% limit; for Llama-3.1-8B it switches \rii{} off.}\label{fig:ksweep}
\end{figure}

\textbf{Number of heads.} \rii{} uses 16 heads in every model. \Cref{fig:ksweep} varies this number from 1 to 128 in seven models. Up to 16 heads, the gain on changed facts
grows and the side effects stay mostly small. With more heads the gain often grows further, but unchanged facts begin to suffer: with
64 heads, \rii{} gains $0.477$ on Qwen3-8B, and loses $0.127$ of the unchanged facts on gpt-oss-20b. Muse-Glimmer-30B is the exception: it gains $0.165$ with 8 heads and nothing with 16. We fixed 16 before this study and kept it. It is a
safe middle, not the best value for each model.

\textbf{Choosing the number automatically.} Some users may want a limit on side effects. \emph{Conformal risk control}
\citep{angelopoulos2024conformal} gives one: it uses a set of examples with known answers, the calibration set, to choose a setting whose expected harm on new examples of the same kind stays below a limit $\alpha$. Conformal methods have been used in language models to set thresholds for fair recommendations \citep{fayyazi2025facter} and fair reasoning \citep{fayyazi2026coft},
and to decide how many answers to sample in training \citep{fayyazi2026cgrpo}. Here they choose the number of heads. We wrote 60 short contexts, a set we call K-Cal, in which some facts change and others do not. For context $i$ and
$K$ heads, the harm $L_i(K)\in[0,1]$ is the share of its questions about unchanged facts that the base model answers correctly and \rii{} does not.
Harm need not grow with $K$, so we use its running maximum $\tilde L_i(K)=\max_{K'\le K}L_i(K')$, with $L_i(0)=0$ (\rii{} off), which does.
Over the sizes $K\in\{1,4,8,16,32,64,128\}$, let $\hat K$ be the largest with $\big(\sum_{i=1}^{n}\tilde L_i(K)+1\big)/(n+1)\le\alpha$
($\hat K=0$ if none), where $n=60$. The rule picks the size $K^\ast\le\hat K$ (or 0) with the highest accuracy on the changed calibration facts.
For a new context that is exchangeable with the calibration contexts, that is, drawn in the same way,
\begin{equation*}\mathbb{E}\big[L(K^\ast)\big]\le\mathbb{E}\big[\tilde L(K^\ast)\big]\le\mathbb{E}\big[\tilde L(\hat K)\big]\le\alpha .\end{equation*}
The last step is conformal risk control for a nondecreasing loss bounded by 1 \citep{angelopoulos2024conformal}. The first two hold for every
context, because $L\le\tilde L$ and $\tilde L$ is nondecreasing, so choosing $K^\ast$ by its gain cannot break the bound. The expectation is over the
calibration set and the new context. It does not cover other kinds of data.

With a limit of 10\%, the rule picks 8 heads for Qwen2.5-7B, 64 for Qwen2.5-14B, 16 for Qwen3-8B, 4 for Mistral-7B, 1 for
gpt-oss-20b and 8 for Muse-Glimmer-30B. For Llama-3.1-8B it switches \rii{} off. On FC-Fresh, this adds $0.086$ \ci{0.060}{0.115} to the gain of Qwen2.5-14B and $0.163$ \ci{0.134}{0.191} to that of Muse-Glimmer-30B, where 16 heads gain nothing, but it costs Mistral-7B $0.347$ \ci{0.297}{0.398}
and Llama-3.1-8B its whole gain of $0.311$. With its 8 heads, Muse-Glimmer-30B also gains on the other tests: PI-LLM accuracy rises from $0.400$ to $0.772$ (16 heads: $0.515$), and changed facts of FC-Para from $0.481$ to $0.558$ (16 heads: $0.439$). With a limit of 5\%, the rule picks fewer than 16 heads in all seven models. The rule is careful because its calibration contexts are hard: \rii{} breaks
more facts there than on FC-Fresh. It is useful when a bound on side effects matters more than the gain.
\FloatBarrier

\section{Models that reason before they answer}\label{app:think}
\begin{figure}[!htb]
\centering\includegraphics[width=.46\textwidth]{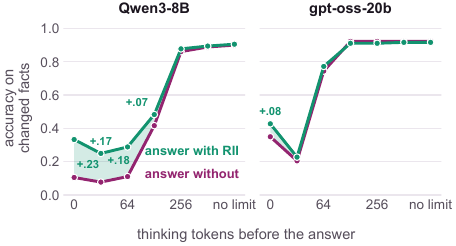}
\caption{\textbf{\rii{} helps when reasoning is short or absent, and only in one of two models once it starts.} Accuracy on 180 changed-fact questions of FC-Fresh when the
model may think for a given number of tokens. The model reads and thinks without \rii{}; only the answer is given with or without it. Numbers mark
significant gains.}\label{fig:think}
\end{figure}

Some models can write out their reasoning before they give the answer. This resolves most changed facts once it is long enough: about 256 tokens for Qwen3-8B and 128 for gpt-oss-20b (\cref{fig:think}). With unlimited
reasoning the two models reach $0.900$ and $0.922$. \rii{} without reasoning reaches $0.333$ and $0.428$, so it does not replace reasoning.

\textbf{Two ways to use \rii{} here.} The \emph{budget} is the number of tokens that the model may write before its answer. At budget 0, \rii{} is the full two-pass method: it acts during reading and answering. For every larger budget, the model reads and reasons
without \rii{}, which then acts only on the answer.

\textbf{Accuracy for the time spent.} We timed Qwen3-8B on one A6000 GPU at the length of these contexts (7{,}574 tokens, mean of three runs).
Reading takes 1.36\,s without and 3.37\,s with \rii{}; each generated token takes 36 or 43\,ms. With one question per
context, \rii{} without reasoning reaches $0.333$ on changed facts in 4.8\,s per question. In the same time the model can reason for 64 tokens, which
reaches $0.111$. Reasoning does better than \rii{} from 128 tokens on: $0.417$ in 7.2\,s, $0.861$ in 11.7\,s with 256 tokens, and $0.900$ in
22.4\,s without a limit. When the 45 questions of a context share one reading, \rii{} needs 1.45\,s per question and the base model 1.19\,s,
while 256 tokens of reasoning need 10.4\,s. \rii{} is cheaper, and reasoning more accurate.

Very short reasoning does not help Qwen3-8B (\cref{fig:think}). If \rii{} is switched on for
the answer only, it adds $0.139$ \ci{0.109}{0.169} on average over 32, 64 and 128 tokens. For gpt-oss-20b this gain is not significant ($0.013$ \ci{-0.015}{0.039}).
After unlimited reasoning, \rii{} changes neither changed nor unchanged facts by more than $0.006$. Re-mentioned facts lose $0.085$
\ci{0.018}{0.182} on gpt-oss-20b and nothing on Qwen3-8B. When \rii{} is also active during the reasoning of gpt-oss-20b, accuracy on changed facts falls from
$0.890$ to $0.857$. We recommend \rii{} for direct answers only.
\FloatBarrier

\section{Efficient implementation}\label{app:fast}
The reference implementation stores the full trace matrix. The sparse implementation computes the gate from the tokens and their
surprisal alone, evaluates the retrieval heads only at the pairs $(s,j)$ that pass the gate, and rebuilds the trace for one block of tokens at a time. All heads use
the fast attention routine of the software library. With 32-bit numbers it matches the reference: output scores agree within $10^{-4}$ and greedy answers are identical. The experiments load the models with 16-bit numbers, which are less precise. There, the reference computes attention in 32 bits and the sparse code in 16, and this rounding changes a few greedy answers: on FC-Fresh, 1.4\% to 6.2\% of the
900 answers differ in at least one character, for the base model as for \rii{}, and accuracy on changed facts moves by at most $0.009$, in either direction. Each comparison in this paper uses one code for all its columns. The sparse code produced the results on OAKS-Novel, of rewriting and of the timing runs, and those of Qwen2.5-7B and 14B, Qwen3-8B, Mistral-7B and Llama-3.1-8B on FC-Para, StateBench and MemConflict. Its
overhead grows with length because gated pairs grow with the square of a cue's repetitions.
\begin{table}[!htb]
\caption{\textbf{\rii{} reads 100k tokens on one GPU.} Reading one PI-LLM stream and generating 64 tokens on one A6000 GPU, with standard attention and with
\rii{}. Means of three runs after a warm-up run (standard deviation at most 0.06\,s). Ratios: \rii{} over standard attention.}\label{tab:fast}
\small\setlength{\tabcolsep}{4pt}\renewcommand{\arraystretch}{1.0}
\begin{tabularx}{\textwidth}{@{}l*{10}{>{\raggedleft\arraybackslash}X}@{}}
\toprule
 & \multicolumn{4}{c}{\textbf{Qwen2.5-7B}} & \multicolumn{6}{c}{\textbf{Llama-3.1-8B}} \\
\cmidrule(lr){2-5}\cmidrule(lr){6-11}
Tokens & 4.1k & 8.1k & 15.6k & 31.2k & 4.1k & 8.1k & 15.6k & 31.1k & 62.0k & 100.7k \\
\midrule
Time (s), standard & 2.3 & 3.0 & 4.5 & 8.4 & 2.6 & 3.4 & 5.3 & 10.2 & 24.3 & 50.2 \\
\rowcolor{jadebg}Time (s), \rii{} & 3.5 & 5.2 & 9.1 & 20.2 & 4.0 & 6.0 & 10.5 & 23.5 & 64.8 & 145.9 \\
Ratio of times & 1.5$\times$ & 1.7$\times$ & 2.0$\times$ & 2.4$\times$ & 1.6$\times$ & 1.7$\times$ & 2.0$\times$ & 2.3$\times$ & 2.7$\times$ & 2.9$\times$ \\
\quad reading the context & 2.4$\times$ & 2.5$\times$ & 2.6$\times$ & 2.8$\times$ & 2.4$\times$ & 2.5$\times$ & 2.6$\times$ & 2.7$\times$ & 3.0$\times$ & 3.1$\times$ \\
\quad writing the answer & 1.2$\times$ & 1.2$\times$ & 1.2$\times$ & 1.2$\times$ & 1.3$\times$ & 1.2$\times$ & 1.2$\times$ & 1.2$\times$ & 1.2$\times$ & 1.1$\times$ \\
\addlinespace[2pt]
Memory (GiB), standard & 15.0 & 15.7 & 17.1 & 20.0 & 15.9 & 16.8 & 18.6 & 22.2 & 29.4 & 38.4 \\
\rowcolor{jadebg}Memory (GiB), \rii{} & 15.2 & 16.1 & 21.2 & 22.3 & 15.9 & 16.9 & 20.0 & 22.5 & 30.5 & 41.2 \\
\bottomrule
\end{tabularx}
 
\end{table}
\end{document}